%% file: main.tex
\documentclass[10pt,twocolumn,letterpaper]{article}

\usepackage[pagenumbers]{cvpr}   % Named arXiv version

\usepackage{graphicx}
\usepackage{caption}
\usepackage{float}

\usepackage[most]{tcolorbox}
\usepackage{listings}

\usepackage{booktabs}
\usepackage{multirow}
\usepackage[table]{xcolor}
\usepackage{array}
\definecolor{accbg}{RGB}{238,245,238}
\definecolor{aurocbg}{RGB}{232,240,252}
\definecolor{bertbg}{RGB}{242,235,252}
\usepackage{tabularx,graphicx}

\usepackage[most]{tcolorbox}
\usepackage{listings}
\usepackage{xcolor}
\definecolor{promptbg}{RGB}{248,248,248}
\definecolor{promptborder}{RGB}{190,190,190}
\newtcolorbox{promptbox}[1][]{
    breakable,
    colback=promptbg,
    colframe=promptborder,
    boxrule=0.6pt,
    arc=1mm,
    left=2mm,
    right=2mm,
    top=1.5mm,
    bottom=1.5mm,
    fonttitle=\bfseries,
    title=#1
}

\input{preamble}
\definecolor{cvprblue}{rgb}{0.21,0.49,0.74}
\usepackage[pagebackref,breaklinks,colorlinks,allcolors=cvprblue]{hyperref}

\def\confName{CVPR}
\def\confYear{2027}

\title{O-JAT: Object-centric Reasoning-Action-Observation Joint Agentic Training for Video Understanding}

\author{
Qi Long\textsuperscript{1} \quad
Ziyi Rong\textsuperscript{2} \quad
Mei Yuan\textsuperscript{$1,\dagger$} \quad
Yizhou Zhao\textsuperscript{1} \\
Lei Wang\textsuperscript{3} \quad
Yang Liu\textsuperscript{1} \quad
Min Xu\textsuperscript{$1,\ddagger$} \\[0.5em]
\textsuperscript{1}Carnegie Mellon University \;
\textsuperscript{2}University of Illinois Urbana-Champaign \;
\textsuperscript{3}Griffith University \\
\href{https://o-jat.github.io/}{\texttt{o-jat.github.io}}
}

\begin{document}
\twocolumn[{
    \renewcommand{\twocolumn}[1][]{#1}
    \maketitle
    \vspace{-20pt}
    \begin{center}
        \begin{minipage}{\textwidth}
            \centering
            \includegraphics[
                width=0.95\linewidth,
                trim={5mm 3.5mm 5mm 3.5mm},
                clip
            ]{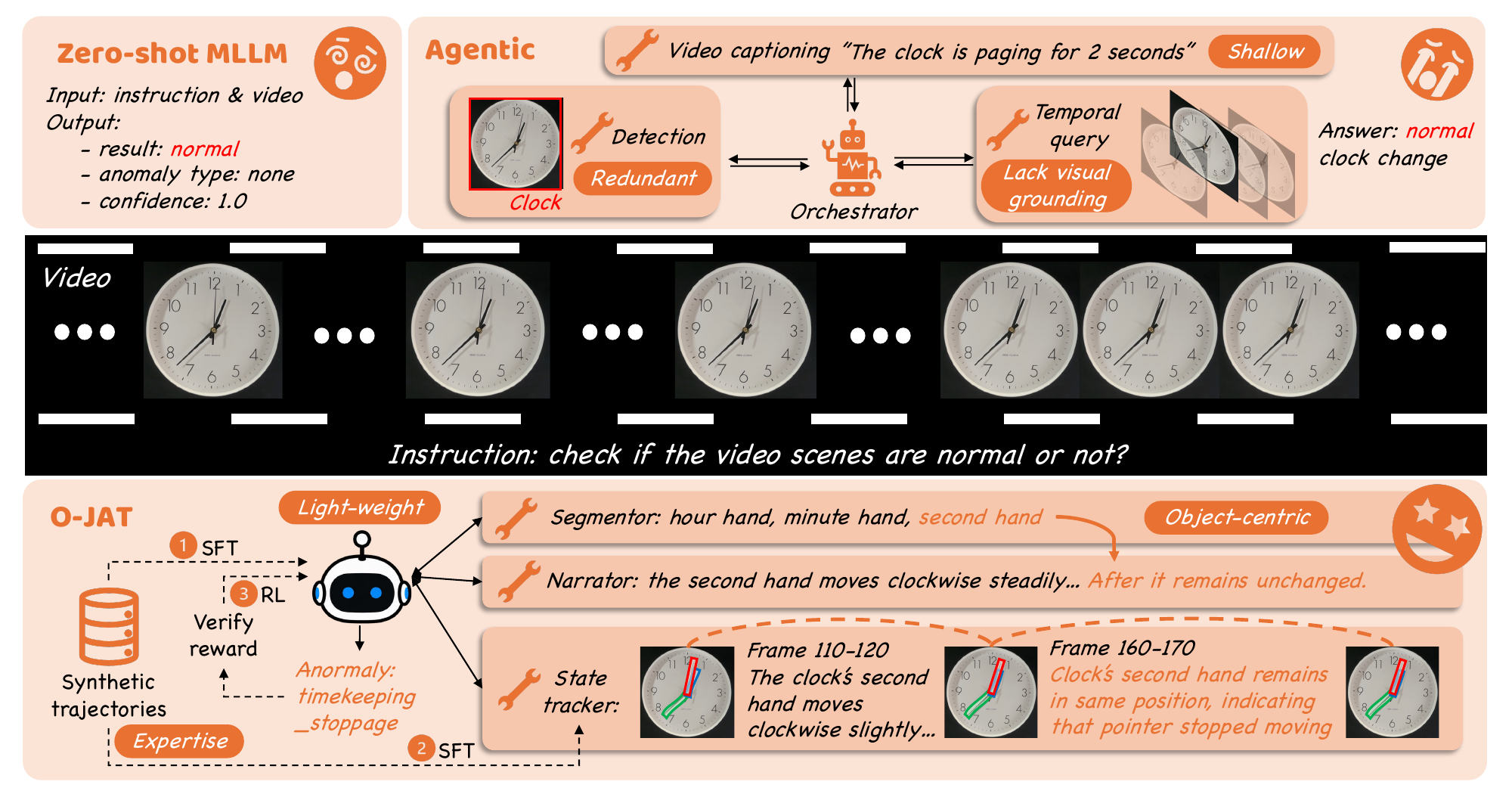}
            \captionof{figure}{The video shows clock stop paging, with instruction asking if model can detect such anomaly. i) Zero-shot MLLM is not fully visual grounded. ii) Existing agentic methods lack in-depth analysis and domain expertise. iii) O-JAT contains object-centric fine-grained tools, a light-weight orchestrator for fast interaction and reasoning-action-observation joint training for domain expertise.}
            \label{fig:teaser}
        \end{minipage}
    \end{center}
}]

\begingroup
\renewcommand{\thefootnote}{\fnsymbol{footnote}}
\footnotetext[2]{Mei Yuan is the project lead.}
\footnotetext[3]{Min Xu is the corresponding author.}
\endgroup

\input{sec/0_abstract}
\input{sec/1_intro}
\input{sec/2_related_work}
\input{sec/3_method}

\input{sec/4_experiment}
\input{sec/5_conclusion}

\clearpage
\paragraph{LLM Usage Statement} For texts, we use GPT6 for grammar correction, \LaTeX formatting and literature verification. For experiments, we use GPT6 for AI-assisted coding, including baseline reimplementation, our method proofreading, experiment logging and monitoring. For visualizations, we use GPT6 for robot icon generation used in our manually created diagrams, and assisting figure and table \LaTeX format editing. We use no LLMs or generative AI tools for research ideas, hypotheses, claims or conclusions.

{
    \small
    \bibliographystyle{ieeenat_fullname}
    \bibliography{main}
}

\input{sec/X_suppl}

\end{document}

%% file: sec/0_abstract.tex
\begin{abstract}

Existing agentic video understanding solutions lack in-depth visual grounding capability or high-speed orchestration that limit their effectiveness and efficiency. We find that object-centric analysis is critical for strongest capability, and reasoning-action-observation joint agentic training leads to unprecedentedly good performance in complex domains. We introduce O-JAT, an agentic system of a light-weight orchestration model and an object-centric operation space of visual grounding tools for fine-grained and fast system coordination, with a subsequent three-stage agentic training strategy that enhances orchestrator's reasoning-action and tracking tool observation for domain expertise. Our method achieves frontier performance on two complex video understanding tasks with much more efficient Qwen3-VL-8B centralized model, including physics-based anomaly detection Phys-AD and human-object interaction HandyVQA, surpassing expensive frontier models including GPT-4o and latest agentic systems.

\end{abstract}

%% file: sec/1_intro.tex
\section{Introduction}
\label{sec:intro}

Video understanding is a critical component for increasingly complex real-world applications such as human-object interaction understanding, embodied intelligence and physical-world reasoning. Solving these tasks requires rigorous analysis, including identifying task-relevant entities, reasoning over interactions, and concluding with physical world knowledge. Therefore, object-centric video reasoning is becoming an increasingly important capability for high level visual cognition, supporting capabilities such as compositional reasoning \cite{kipf2022conditional, NEURIPS2020_8511df98}.

Recent advances in Multimodal Large Language Models (MLLM) have made it possible to perform video understanding by jointly processing sampled video frames and natural-language queries via reasoning-action-observation agentic loops \cite{chen2023videollmmodelingvideosequence, yao2023react, NEURIPS2023_d842425e, NEURIPS2023_77c33e6a}. To strengthen their capabilities, recent approaches augment such agentic framework with external tools, such as video captioning, depth rendering, zooming, etc \cite{tang2025objectmllm, fan2025videoagent, zhi2025videoagent, Wu_2026_CVPR, yuan2026vad}, and training on orchestrator and visual modules \cite{Jiang_2026_CVPR, Li_2026_CVPR, yuan2025thinkvideosagenticlongvideo}. Their tool space covers broad range but lacks object-centric analysis in-depth, limiting their effectiveness when generalize to complex domains. Prior systems often rely on large orchestrators that require heavy time and computational cost. Yet without sufficient training over all aspects of reasoning, action, and observation, the agentic system's reasoning capability is limited by tool space quality and scarce in domain knowledge.

To address these challenges, we introduce O-JAT, a trainable object-centric agentic framework for video understanding. Our agentic system is organized as a light-weight MLLM for orchestration and three object-centric tools as its action space, so that the system can execute fine-grained object-centric analysis on demand and do fast orchestration. Besides, our agentic system is trained following a three-stage strategy to enhance orchestrator reasoning-action and tool observation, achieving state-of-the-art (SOTA) performance on PhysAD and HandyVQA with Qwen3-VL-8B.

Our contributions are threefold:
\begin{itemize}
    \item We introduce an object-centric agentic framework for video understanding, with a light-weight central orchestrator and a set of fine-grained object-centric tools.
    \item We develop a three-stage agentic training strategy that enhance system reasoning, action and observation capabilities, achieving domain-specific expertise.
    \item We achieve SOTA effectiveness and competitive efficiency on complex physical reasoning and human-object interaction reasoning tasks, with 8B orchestrators.
\end{itemize}
% First, We introduce a multi-agent framework for object-centric video reasoning domain, in which a lightweight central orchestrator dynamically interacts with a set of object-centric tools, allowing the system to incorporate new capabilities adaptively. Second, we develop an agentic training strategy that trains a compact orchestrator as well as enhances agentic tools to coordinate multi-step observation and reasoning, reducing the dependence on repeatedly invoking a large general-purpose MLLM while maintaining competitive video-understanding performance. Third, we introduce object-centric reinforcement learning with verifiable rewards, explicitly optimizing tool selection, structured reasoning, and task-level correctness for object-centric video understanding.

%% file: sec/2_related_work.tex
\section{Related Work}
\label{sec:related-work}

\noindent\textbf{Agentic systems for video understanding.} The emergence of tool-using language models has provided a new paradigm for decomposing complex reasoning into agentic interactions with external environments. ReAct \cite{yao2023react} formalizes this process by interleaving reasoning, actions, and observations. This paradigm has recently been extended to video reasoning, where agents can acquire evidence from pre-defined control flow \cite{tang2025objectmllm, Wu_2026_CVPR, yuan2026vad}. Other works allow MLLMs to actively emit tool calls \cite{zhi2025videoagent, yuan2025thinkvideosagenticlongvideo}. These approaches demonstrate that adaptive evidence acquisition can substantially boost reasoning capability. More recent methods \cite{fan2025videoagent, Li_2026_CVPR, shi2026weaver, dai2026sagent} expand the action space to include visual operations, including zooming, detection and spatial reconstruction. Similarly, we build the agentic system with one orchestrator MLLM to use tools actively. Differently, our heterogeneous action space operations empower detailed object-centric analysis, shifting agentic video understanding from general scene exploration toward adaptive composition of object-centric capabilities.

\noindent\textbf{Agentic training.} Agentic training is widely applied for adapting agent systems to specific domains. InstructGPT \cite{NEURIPS2022_b1efde53} established a widely adopted pipeline including supervised fine-tuning (SFT) followed by reinforcement learning (RL) from human feedback. For supervised cold start, collecting detailed human-generated trajectories for training is expensive. STaR \cite{NEURIPS2022_639a9a17} introduced a scalable alternative by filtering and regenerations of the model. For RL stage, more advanced work proposes to use RL from verifiable reward (RLVR) for alignment \cite{Guo_2025}. In the video domain, Weaver \cite{shi2026weaver} applies training on orchestrator but leaves tools frozen, while VideoExplorer \cite{yuan2025thinkvideosagenticlongvideo} applied SFT and RL for planner reasoning via trajectory preference but lacks in-depth visual grounding. Our work extends these post-training ideas to tool-mediated object-centric video understanding. Innovatively, our synthetic multi-round interaction trajectories are used to enhance not only the main orchestrator MLLM reasoning-action, but also the object-centric tracking tool observation, via a three-stage disentangled training method, leading to a new paradigm of trainable object-centric agentic system for video understanding.

%% file: sec/3_method.tex
\begin{figure*}[t]
    \centering
    \includegraphics[
        width=\textwidth,
        trim={6.5mm 6.5mm 6.5mm 6.5mm},
        clip
    ]{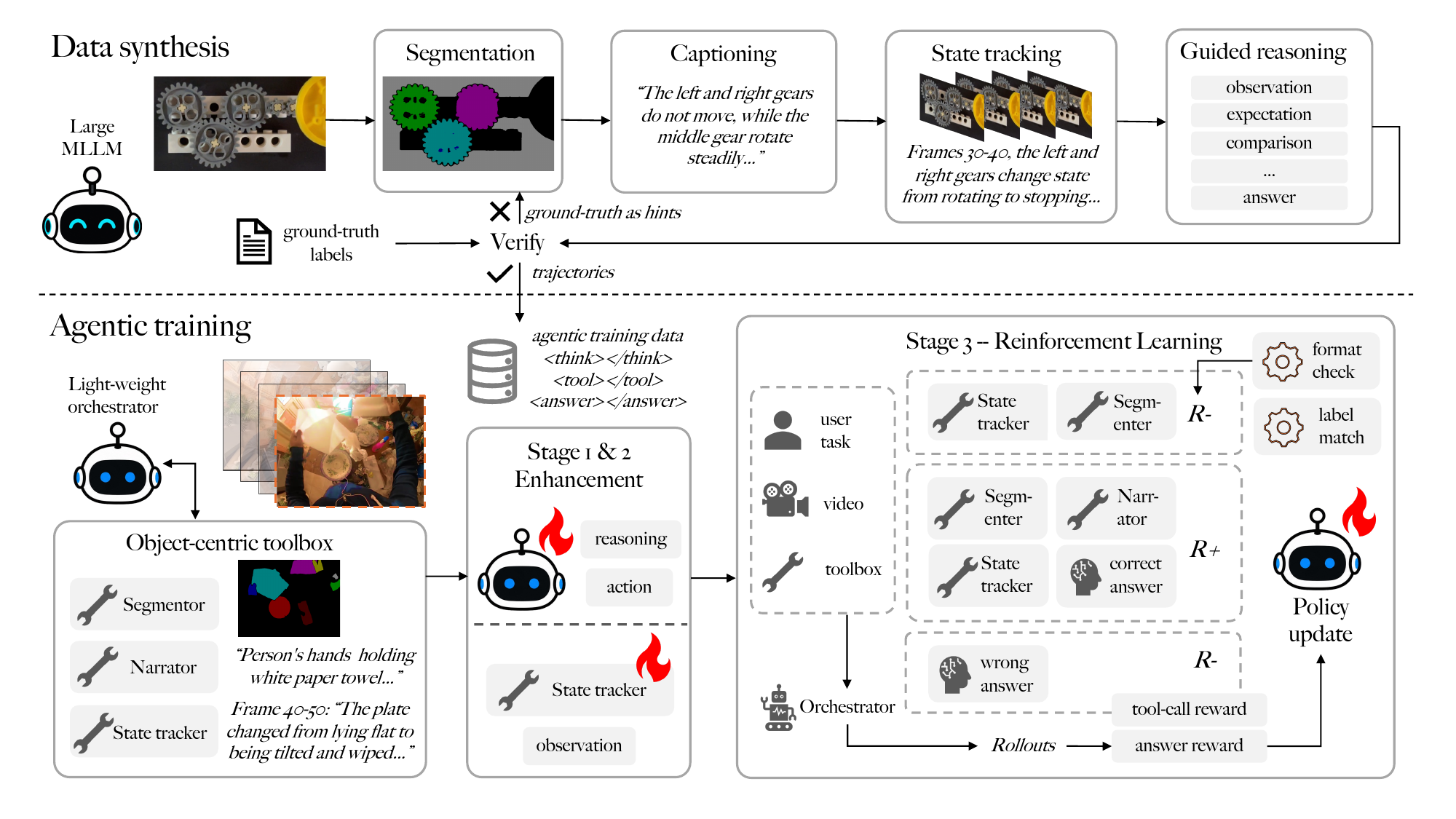}
    \caption{Overview of O-JAT. (a) Large MLLM strictly follows segmentation, caption generation, object tracking and rule-guided reasoning for high-quality trajectories. (b) Agentic system contains a light-weight orchestrator and object-centric toolbox free for calling. (c) Three-stage agentic training, including supervised tool and orchestrator enhancement and orchestrator reinforcement learning, is applied for reasoning-action-observation joint training and domain expertisation.}
    \vspace{-10pt}
    \label{fig:method}
\end{figure*}

\section{Method}
\label{sec:method}

Our method contains three modules as shown in Fig. \ref{fig:method} including an agentic framework (\S\ref{sec:agentic-framework}) of orchestrator interacting with object-centric tools, enhanced with synthetic data (\S\ref{sec:data-synthesis}) and three-stage agentic training (\S\ref{sec:agentic-training}).

\subsection{Agentic Framework}
\label{sec:agentic-framework}

Our agentic framework contains a light-weight orchestration model and an action space of three object-centric tools.

\noindent\textbf{Orchestrator.} The orchestrator can interact with the environment by emitting tool calls. At each step, it has access to the full interaction history, including past reasoning, action and tool observations. Based on this context, the orchestrator generates a reasoning trace and selects an action, which either invokes another tool or concludes final answer.  

\noindent\textbf{Tool kits.} Our tool kit consists of an object segmenter, an object-conditioned narrator, and an object state tracker. The object segmenter generates segmentation masks given sampled video frames. The object-conditioned narrator generates video captions centralized in identified objects. The object state tracker generates object state changes between frames in text format. All of them are implemented as executable functions, with tool name, arguments and description as interface for orchestration. Details in appendix \S\ref{supp-sec:implement}.

\subsection{Data Synthesis}
\label{sec:data-synthesis}

We present our procedure for synthesizing high-quality training data without human step-wise annotation. Inspired by STaR \cite{NEURIPS2022_639a9a17}, we adapt reasoning-trace synthesis to the generation of agentic interaction trajectories. We employ SOTA teacher MLLM to solve the given training tasks by following a pre-defined control flow of using object-centric tools, which contains segmentation, caption generation, state tracking and final rule-based guided reasoning. We then select high-quality generations through ground-truth label verification, keeping trajectories with verified correct answer. The discarded cases are regenerated with ground-truth label injected as hint. Within a maximum number of retries, we retain the best generation.

After obtaining the synthesized training set, we further do manual cleaning and formatting. Firstly, we clean out metrics hacking samples, which have incorrect trajectory though attaining high verification score, via human check. Subsequently, each clean multi-step trajectory is decomposed into one training sample per interaction step while preserving the complete interaction history available at that step. We serialize different output components using special string tags: \texttt{<think>}, \texttt{<tool>}, \texttt{<information>}, \texttt{<answer>}. More details are provided in appendix \S\ref{supp-sec:implement}.

\subsection{Agentic Training}
\label{sec:agentic-training}

To enhance the agentic system, we innovatively extend full aspects of orchestrator reasoning, action and tracking tool observation via a three-stage training strategy.

Given the high-quality synthesized data, we perform SFT for tool observation and orchestrator reasoning-action joint enhancement, where joint refers to full coverage of all three aspects. The process adapts the standard autoregressive objective for joint optimization in Eq.~\eqref{eq:SFT}:
\begin{equation}
\label{eq:SFT}
\begin{aligned}
\mathcal{L}_{\mathrm{SFT}}
(\boldsymbol{\theta}_{\mathrm{tool}},
 \boldsymbol{\theta}_{\mathrm{orch}})
=
-\sum_{j\in\{\mathrm{tool},\mathrm{orch}\}}\\
\mathbb{E}_{(x,y)\sim\mathcal{D}_{\mathrm{SFT}}^{j}}
\left[
\frac{1}{|y|}
\sum_{t=1}^{|y|}
\log
\pi_{\boldsymbol{\theta}_{j}}
\left(
y_t \mid x, y_{<t}
\right)
\right].
\end{aligned}
\end{equation}
Here, $\boldsymbol{\theta}_{\mathrm{tool}}$ and $\boldsymbol{\theta}_{\mathrm{orch}}$ denote the tool and orchestrator parameter vectors, respectively. For $j=\mathrm{tool}$, the target sequence $y$ contains the tool-generated observation; for $j=\mathrm{orch}$, it contains the orchestrator's reasoning-action output. Since observation and reasoning-action are generated by two isolated policy models, we further disentangle the enhancement via separate masking on loss of different aspects and update on tool and orchestrator in parallel.

To stabilize subsequent reinforcement learning, we keep tool space frozen and do contextual bandit RL training on enhanced orchestrator only. This stage further aligns orchestrator policy model with conditional improved decisions, including tool invocation, evidence grounding and expert reasoning in complex task domain.

\noindent\textbf{Tool enhancement.}
As visual grounding is important for MLLM reasoning, we hold the hypothesis that stronger tool capabilities are critical for improving the performance of an agentic system on video understanding tasks. As we observed, MLLM is highly capable of simple tasks including object identification and captioning with little gain from fine-tuning. Therefore, our agentic training system does supervised training on only fine-grained visual observation. On the first stage, we perform SFT on the MLLM within object-tracking tool for more accurate frame-wise object state change using answer-filtered teacher trajectories.

\noindent\textbf{Orchestrator enhancement.}
Unlike a pretrained MLLM used directly for inference, the orchestrator in an agentic system requires robust capabilities in both reasoning and action. We therefore perform SFT to help it learn the specialized tags, tool-call format, and chain-of-thought reasoning procedure on the second stage. For tool-calling steps, this stage targets enhancing tool selection, tool invocation, and result summarization. For answering step, it targets enhancing chain-of-thought reasoning over the collected evidence.

\noindent\textbf{Orchestrator RL.}
On the third stage, once the supervised fine-tuned orchestrator is capable of selecting and invoking tools in the correct format, we further perform Reinforcement Learning with Verifiable Rewards (RLVR) to make it domain expert without conditioning on contextual immediate gold decision. We adopt GRPO \cite{shao2024deepseekmathpushinglimitsmathematical} to optimize the orchestrator policy $\pi_{\boldsymbol{\theta}_{\mathrm{orch}}}$ using the objective in Eq.~\eqref{eq:grpo},
\begin{equation}
\label{eq:grpo}
\begin{aligned}
\mathcal{L}_{\mathrm{GRPO}}(\boldsymbol{\theta}_{\mathrm{orch}})
={}&
-\mathbb{E}_{\substack{
x \sim \mathcal{D}_{\mathrm{RL}},\\
\{y^{(i)}\}_{i=1}^{G}
\sim
\pi_{\boldsymbol{\theta}_{\mathrm{orch,old}}}(\cdot \mid x)
}}
\Bigg[
\frac{1}{G}
\sum_{i=1}^{G}
\frac{1}{|y^{(i)}|}
\\
&
\sum_{t=1}^{|y^{(i)}|}
\Bigg(
\min\Big(
r_{i,t}(\boldsymbol{\theta}_{\mathrm{orch}})\hat{A}_{i},
\\
&\quad
\operatorname{clip}
\big(
r_{i,t}(\boldsymbol{\theta}_{\mathrm{orch}}),
1-\epsilon,
1+\epsilon
\big)
\hat{A}_{i}
\Big)
\\
&
-\beta
D_{\mathrm{KL}}
\left(
\pi_{\boldsymbol{\theta}_{\mathrm{orch}}}
\,\|\,
\pi_{\mathrm{ref}}
\right)
\Bigg)
\Bigg]
\end{aligned}
\end{equation}
where $r_{i,t}(\boldsymbol{\theta}_{\mathrm{orch}})$ is token-level policy ratio of current and old policy, $x$ denotes the current interaction context, $y^{(i)}$ denotes the $i$-th sampled completion in a group of size $G$, $\hat{A}_i$ denotes its group-relative advantage, $\pi_{\boldsymbol{\theta}_{\mathrm{orch}}}$ is the rollout policy, and $\pi_{\mathrm{ref}}$ is the reference policy.

To avoid long-term credit assignment, we follow the data-synthesis setup and perform contextual one-step optimization. Since SFT aligned orchestrator with teacher model, given a particular interaction-history context, it generates only the next interaction step and receives the corresponding reward based on that single step.

For tool-calling steps, we design rewards based on valid agentic formatting and valid tool calling. For agentic formatting, we assign $r_{\text{f}}=0.5$ if the model uses the correct thinking followed by acting format, and 0 otherwise. For tool invocation, we assign $r_{\text{c}}$, a maximum of 0.5, including 0.1 given for each satisfied rules of valid tool name, sufficient arguments, valid tool order, not repetitive and executable tool invocation. The final tool call reward is a summation of agentic formatting and tool calling as Eq.~\eqref{eq:reward-tool}.
\begin{equation}
\label{eq:reward-tool}
R_{\text{t}}
=
r_{\text{f}}
+
r_{\text{c}}
\end{equation}

For the final-answer step, we design rewards that focus on agentic formatting and correctness. We experimented around different reward signal setups, including a weighted summation of format and correctness score. As we observed, gated reward design is more effective as it penalizes seldom format mismatch and enlarge answer correctness differences. Therefore, the final-answer reward is formulated as a format-gated version of ground-truth matching Eq.~\eqref{eq:reward-answer}. For agentic formatting, we assign $r_{\text{f}}=1$ if the model uses the correct \texttt{<think>} and \texttt{<answer>} format, and 0 otherwise. For correctness, we assign $r_{\text{m}}\in[0,1]$ based on metric computation against ground-truth labels, including exact match and qualitative evaluation.
\begin{equation}
\label{eq:reward-answer}
R_{\text{a}}
=
r_{\text{f}}
\cdot
r_{\text{m}},
\end{equation}

%% file: sec/4_experiment.tex
\definecolor{physadbg}{RGB}{232,240,252}
\definecolor{handybg}{RGB}{242,235,252}
\definecolor{sectionbg}{RGB}{235,235,235}

\begin{table*}[t]
\centering
\caption{Overall performance on Phys-AD and HanDyVQA across different paradigms. * denotes fine-tuned models. Ours-Untrained refers to our agentic system without any tuning. HanDyVQA Completion indicates the valid-response rate over testset, with Accuracy computed over valid ones. Best metrics highlighted in bold, second-best underlined. Latency is compared among Agentic ReAct methods.}
\label{tab:overall-main-results}

\small
\setlength{\tabcolsep}{2pt}
\renewcommand{\arraystretch}{1.15}

\begin{tabular}{
>{\raggedright\arraybackslash}p{\dimexpr0.16\textwidth-2\tabcolsep\relax}
>{\centering\arraybackslash}p{\dimexpr0.14\textwidth-2\tabcolsep\relax}
>{\centering\arraybackslash}p{\dimexpr0.14\textwidth-2\tabcolsep\relax}
>{\centering\arraybackslash}p{\dimexpr0.09\textwidth-2\tabcolsep\relax}
>{\centering\arraybackslash}p{\dimexpr0.09\textwidth-2\tabcolsep\relax}
>{\centering\arraybackslash}p{\dimexpr0.09\textwidth-2\tabcolsep\relax}
>{\centering\arraybackslash}p{\dimexpr0.11\textwidth-2\tabcolsep\relax}
>{\centering\arraybackslash}p{\dimexpr0.09\textwidth-2\tabcolsep\relax}
>{\centering\arraybackslash}p{\dimexpr0.09\textwidth-2\tabcolsep\relax}
}
\toprule

\multirow{2}{*}{\textbf{Method}}
& \multicolumn{2}{c}{\textbf{MLLM}}
& \multicolumn{3}{c}{\textbf{Phys-AD}}
& \multicolumn{3}{c}{\textbf{HanDyVQA}} \\

\cmidrule(lr){2-3}
\cmidrule(lr){4-6}
\cmidrule(lr){7-9}

& \textbf{Orchestrator}
& \textbf{Tool Space}
& \shortstack{\textbf{AUROC}$\uparrow$}
& \shortstack{\textbf{BERT}$\uparrow$}
& \shortstack{\textbf{Latency}$\downarrow$}
& \shortstack{\textbf{Completion}$\uparrow$}
& \shortstack{\textbf{Accuracy}$\uparrow$}
& \shortstack{\textbf{Latency}$\downarrow$} \\

\midrule

\multicolumn{9}{c}{\cellcolor{sectionbg}\textbf{MLLM}} \\

Zero-shot
& Qwen3-VL-32B
& -
& 0.496 & 0.842 & 7.33
& \textbf{0.998} & \underline{0.671} & 2.51 \\

Zero-shot
& GPT-4o
& -
& \underline{0.535} & \underline{0.928} & 2.21
& 0.664 & 0.656 & 5.33 \\

\midrule

\multicolumn{9}{c}{\cellcolor{sectionbg}\textbf{Pipeline}} \\

ObjectMLLM \cite{tang2025objectmllm}
& Llama3-8B*
& -
& 0.499 & -- & 54.48
& 0.923 & 0.308 & 52.39 \\

O-VAD \cite{yuan2026vad}
& Qwen3-VL-32B
& Qwen3-VL-32B
& 0.527 & 0.741 & 134.54
& 0.891 & 0.663 & 229.65 \\

\midrule

\multicolumn{9}{c}{\cellcolor{sectionbg}\textbf{Agentic ReAct}} \\

VideoAgent \cite{fan2025videoagent}
& Qwen3-VL-32B
& Qwen3-VL-32B
& 0.476 & 0.892 & \textbf{21.31}
& 0.652 & 0.418 & 21.02 \\

VideoExplorer \cite{yuan2025thinkvideosagenticlongvideo}
& Qwen2.5-7B*
& Qwen3-VL-32B
& 0.504 & 0.795 & 74.81
& 0.447 & 0.573 & 81.66 \\

% Ours-Untrained
% & Qwen3-VL-4B
% & Qwen3-VL-32B
% & 0.461 & 0.567 & 9.22
% & & & \\

% \textbf{Ours}
% & Qwen3-VL-4B*
% & Qwen3-VL-32B*
% & \underline{0.551} & \underline{0.935} & 53.15
% & & & \\

Ours-Untrained
& Qwen3-VL-8B
& Qwen3-VL-32B
& 0.480 & 0.844 & \underline{41.15}
& 0.795 & 0.608 & \textbf{9.98} \\

\textbf{Ours}
& Qwen3-VL-8B*
& Qwen3-VL-32B*
& \textbf{0.552} & \textbf{0.941} & 55.45
& \underline{0.944} & \textbf{0.674} & \underline{10.88} \\

\bottomrule
\end{tabular}

\vspace{-8pt}

\end{table*}

\section{Experiment Setup}
\label{sec:experiment}

We conduct experiments on two challenging tasks in video understanding: physics-grounded video anomaly detection and human--object interaction reasoning.

Phys-AD \cite{11094186} is a physics grounded video dataset for anomaly detection. Its scenes contain 22 object categories and 47 object anomaly types. We resplit the dataset for similar abnormal video ratio in both trainset and testset with details in appendix \S\ref{supp-sec:dataset}. We use the original task instruction for anomaly identification, anomaly type and score prediction. We report two effectiveness metrics: (i) video-level binary anomaly prediction AUROC, and (ii) semantic-level BERT score match for for anomaly-type label similarity, which is done by embedding the model generated anomaly type text or "Normal" and the ground-truth label with BERT model \cite{DBLP:journals/corr/abs-1810-04805} separately, then compute the cosine similarity. We further reserve two objects from training as out-of-domain test subsets. HanDyVQA \cite{Tateno_2026_CVPR} is a video question-answering benchmark for human-object interaction understanding. We adapt the dataset with details in appendix \S\ref{supp-sec:dataset}. We follow the official HandyVQA setup to report two effectiveness metrics separately: (i) valid-response ratio and (ii) multi-choice question accuracy. Moreover, We report orchestrator-only latency, which is average time it spends on reasoning, calling tools and answering, excluding tool execution to isolate coordinator overhead, in seconds per video, on same subset.

% HanDyVQA \cite{Tateno_2026_CVPR} is a video question-answering benchmark for fine-grained hand--object interaction dynamics, built from short egocentric video clips in Ego4D~\cite{grauman2022ego4d}. For training, we select four question categories that are most relevant to dynamic object understanding: Process, Location, State Change, and Object Parts. These categories include 750 samples and emphasize how objects and object parts move, interact with hands or tools, and transition between states. For evaluation, we use the original HanDyVQA test split and report multiple-choice accuracy over all question categories. We employ GPT-4.1 as an LLM judge to evaluate the semantic quality of generated reports with respect to the ground-truth answers. The judge assigns a continuous Semantic Alignment Score (SAS) between 0 and 1, with higher scores indicating stronger alignment.

\begin{figure}[t]
    \centering
    \includegraphics[
        width=0.47\textwidth,
        trim={12mm 44mm 10mm 7mm},
        clip
    ]{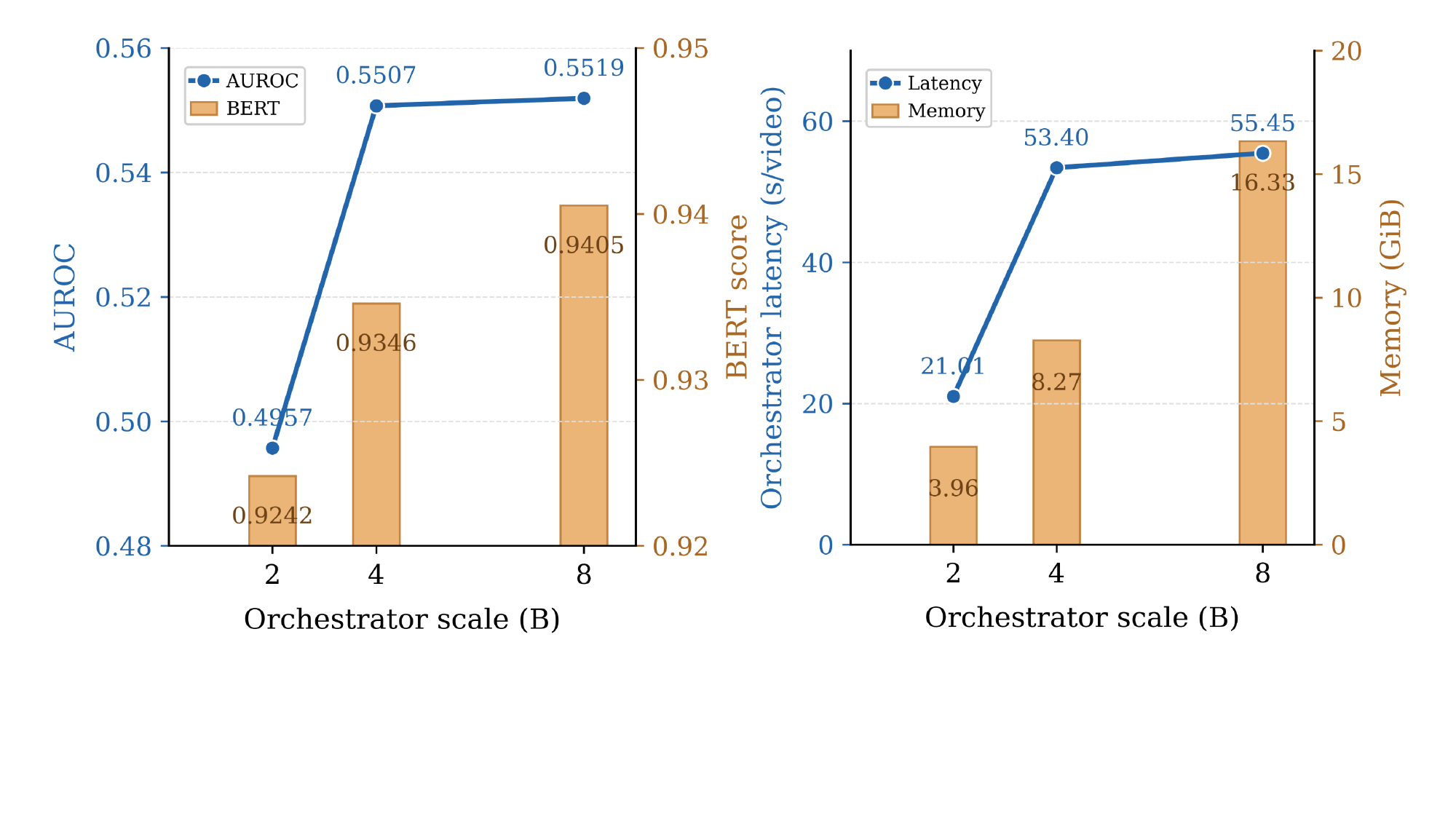}
    \caption{Comparison of different orchestrator model scales, including effectiveness (left) and efficiency (right) on Phys-AD.}
    \vspace{-10pt}
    \label{fig:scaling}
\end{figure}

Our implementation details are in appendix \S\ref{supp-sec:implement}. We compare SOTA methods, including MLLM zero-shot, pipeline and agentic three categories, with adaptation details in appendix \S\ref{supp-sec:baseline}. The main result of Phys-AD and HandyVQA dataset is shown in Tab. \ref{tab:overall-main-results}. The Out-Of-Domain experiment results of Phys-AD subsets is shown in Tab. \ref{tab:physad-ood}, which includes two objects completely excluded from training.

\begin{table*}[t]
\centering
\caption{Per-object performance on the Phys-AD full test split. Ours-un denotes Ours-untrained, Explorer denotes VideoExplorer. The highest score for each metric is in bold, and second-highest is underlined. Average is computed over all samples.}
\label{tab:physad-main-result}

\small
\setlength{\tabcolsep}{2pt}
\renewcommand{\arraystretch}{1.05}

\begin{tabular}{
>{\raggedright\arraybackslash}p{\dimexpr0.15\textwidth-2\tabcolsep\relax}
*{8}{>{\centering\arraybackslash}p{\dimexpr0.105\textwidth-2\tabcolsep\relax}}
}
\toprule

\multirow{2}{*}{\textbf{Subset}}
& \multicolumn{4}{c}{\textbf{AUROC}$\uparrow$}
& \multicolumn{4}{c}{\textbf{BERT}$\uparrow$} \\

\cmidrule(lr){2-5}
\cmidrule(lr){6-9}

& \textbf{\shortstack{Ours-un}}
& \textbf{O-VAD}
& \textbf{\shortstack{Explorer}}
& \textbf{Ours}
& \textbf{\shortstack{Ours-un}}
& \textbf{O-VAD}
& \textbf{\shortstack{Explorer}}
& \textbf{Ours} \\

\midrule

ball
& 0.625 & \underline{0.700} & 0.455 & \textbf{0.747}
& 0.822 & 0.739 & \underline{0.832} & \textbf{0.947} \\

button
& 0.459 & 0.450 & \underline{0.516} & \textbf{0.721}
& \underline{0.852} & 0.791 & 0.836 & \textbf{0.941} \\

car
& \underline{0.632} & \textbf{0.740} & 0.514 & 0.608
& \underline{0.866} & 0.768 & 0.735 & \textbf{0.899} \\

caster\_wheel
& 0.265 & 0.231 & \underline{0.482} & \textbf{0.560}
& 0.800 & 0.720 & \underline{0.865} & \textbf{0.919} \\

clip
& 0.361 & \underline{0.538} & 0.514 & \textbf{0.706}
& \underline{0.884} & 0.700 & 0.638 & \textbf{0.921} \\

clock
& \underline{0.567} & \textbf{0.633} & 0.444 & 0.543
& \underline{0.931} & 0.770 & 0.852 & \textbf{0.941} \\

fan
& \underline{0.577} & 0.547 & 0.513 & \textbf{0.616}
& 0.790 & 0.724 & \underline{0.836} & \textbf{0.959} \\

gear
& 0.391 & 0.445 & \underline{0.527} & \textbf{0.580}
& 0.826 & 0.727 & \underline{0.847} & \textbf{0.939} \\

hinge
& 0.336 & 0.491 & \underline{0.493} & \textbf{0.522}
& \underline{0.813} & 0.730 & 0.571 & \textbf{0.948} \\

liquid
& \underline{0.545} & 0.543 & 0.459 & \textbf{0.607}
& 0.719 & 0.647 & \underline{0.841} & \textbf{0.911} \\

lock
& 0.361 & \underline{0.631} & \textbf{0.643} & 0.401
& \underline{0.934} & 0.815 & 0.655 & \textbf{0.961} \\

magnet
& \textbf{0.814} & \underline{0.691} & 0.522 & 0.624
& 0.766 & 0.657 & \underline{0.880} & \textbf{0.952} \\

rolling\_bearing
& \textbf{0.551} & \underline{0.539} & 0.429 & 0.460
& \underline{0.895} & 0.837 & 0.783 & \textbf{0.911} \\

rubber\_band
& 0.562 & \underline{0.588} & 0.574 & \textbf{0.602}
& \underline{0.885} & 0.631 & 0.853 & \textbf{0.930} \\

servo
& 0.368 & \underline{0.442} & 0.415 & \textbf{0.497}
& \underline{0.835} & 0.832 & 0.780 & \textbf{0.954} \\

slide
& 0.377 & 0.352 & \underline{0.404} & \textbf{0.471}
& \underline{0.879} & 0.729 & 0.841 & \textbf{0.930} \\

spherical\_bearing
& 0.424 & \underline{0.499} & \textbf{0.580} & 0.330
& \underline{0.827} & 0.722 & 0.808 & \textbf{0.972} \\

toothpaste
& 0.509 & \underline{0.545} & \textbf{0.559} & 0.453
& 0.856 & 0.797 & \underline{0.880} & \textbf{0.949} \\

usb
& 0.549 & \underline{0.551} & \textbf{0.606} & 0.500
& \underline{0.912} & 0.784 & 0.716 & \textbf{0.963} \\

zipper
& 0.430 & \underline{0.493} & 0.488 & \textbf{0.499}
& 0.790 & 0.688 & \underline{0.850} & \textbf{0.957} \\

\midrule

\textbf{Average}
& 0.480 & \underline{0.527} & 0.504 & \textbf{0.552}
& \underline{0.844} & 0.741 & 0.795 & \textbf{0.941} \\

\bottomrule
\end{tabular}
\end{table*}

\begin{table*}[t]
\centering
\caption{Per-category accuracy and completion ratio on the HanDyVQA single-answer test set. Ours-un denotes Ours-untrained, Explorer denotes VideoExplorer. Highest metric is in bold, second-highest is underlined. Average is computed over completed samples.}
\label{tab:handyvqa-category-result}

\small
\setlength{\tabcolsep}{2pt}
\renewcommand{\arraystretch}{1.05}

\begin{tabular}{
>{\raggedright\arraybackslash}p{\dimexpr0.15\textwidth-2\tabcolsep\relax}
*{8}{>{\centering\arraybackslash}p{\dimexpr0.105\textwidth-2\tabcolsep\relax}}
}
\toprule

\multirow{2}{*}{\textbf{Category}}
& \multicolumn{4}{c}{\textbf{Completion Ratio}$\uparrow$}
& \multicolumn{4}{c}{\textbf{Accuracy}$\uparrow$} \\

\cmidrule(lr){2-5}
\cmidrule(lr){6-9}

& \textbf{\shortstack{Ours-un}}
& \textbf{O-VAD}
& \textbf{\shortstack{Explorer}}
& \textbf{Ours}
& \textbf{\shortstack{Ours-un}}
& \textbf{O-VAD}
& \textbf{\shortstack{Explorer}}
& \textbf{Ours} \\

\midrule

Location
& 0.742 & \underline{0.882} & 0.581 & \textbf{0.957}
& 0.493 & \underline{0.573} & 0.481 & \textbf{0.607} \\

Parts
& 0.796 & \underline{0.925} & 0.366 & \textbf{0.946}
& \underline{0.635} & 0.616 & 0.618 & \textbf{0.716} \\

Process
& 0.809 & \underline{0.843} & 0.472 & \textbf{0.921}
& 0.542 & \textbf{0.653} & \underline{0.643} & 0.610 \\

State
& 0.772 & \underline{0.880} & 0.435 & \textbf{0.891}
& \underline{0.634} & \textbf{0.691} & 0.575 & 0.585 \\

Action
& 0.844 & \underline{0.900} & 0.378 & \textbf{0.989}
& 0.632 & \underline{0.679} & 0.618 & \textbf{0.708} \\

Objects
& 0.826 & \underline{0.935} & 0.457 & \textbf{0.978}
& 0.789 & \underline{0.860} & 0.524 & \textbf{0.933} \\

\midrule

\textbf{Average}
& 0.795 & \underline{0.891} & 0.447 & \textbf{0.944}
& 0.608 & \underline{0.663} & 0.573 & \textbf{0.674} \\

\bottomrule
\end{tabular}

\vspace{-8pt}

\end{table*}

% \begin{tabVle}[t]
% \centering
% \caption{Out-of-domain performance on the single-correct-answer HanDyVQA subsets.}
% \label{tab:handyvqa-ood}

% \small
% \setlength{\tabcolsep}{3pt}
% \renewcommand{\arraystretch}{1.15}

% \begin{tabular*}{\columnwidth}{
% @{\extracolsep{\fill}}l*{4}{c}@{}
% }
% \toprule

% \multirow{2}{*}{\textbf{OOD Subset}}
% & \multicolumn{2}{c}{\textbf{Accuracy}}
% & \multicolumn{2}{c}{\textbf{LLM Judge Score}} \\

% \cmidrule(lr){2-3}
% \cmidrule(lr){4-5}

% & \textbf{Untrained}
% & \textbf{Ours}
% & \textbf{Untrained}
% & \textbf{Ours} \\

% \midrule

% action
% & 0.533
% & 0.700
% & 0.621
% & -- \\

% objects
% & 0.652
% & 0.913
% & 0.761
% & -- \\

% \bottomrule
% \end{tabular*}

% \vspace{-9pt}

% \end{table}

\section{Discussion}
\label{sec:discussion}

\noindent\textbf{Frontier physics-based reasoning.} As shown in Tab. \ref{tab:overall-main-results}, under evaluated settings, our method achieves best performance on both AUROC (0.552) and BERT score (0.941) metrics of Phys-AD, surpassing frontier zero-shot GPT-4o (AUROC +0.017 / BERT +0.013), pipeline-based O-VAD (+0.025 / +0.200) and all prior agentic ReAct methods including VideoAgent (+0.076 / +0.049) and VideoExplorer (+0.048 / +0.146). A detailed per-object result in Tab. \ref{tab:physad-main-result} shows our method achieve best AUROC on 12 out of 20 subsets and best BERT score on all subsets, compared to SOTA pipeline and agentic methods. This shows O-JAT's strong capability in physical anomaly detection, not only on video-level detection, but also on cause identification. 

\noindent\textbf{Strong human-object interaction reasoning.} On the HanDyVQA, our method achieves best performance on Accuracy (0.674) and second best on Completion (0.944), outperforming O-VAD (+0.011 / +0.054), VideoAgent (+0.256 / +0.292), and VideoExplorer (+0.101 / +0.497), while remaining competitive with larger zero-shot models, including GPT-4o and Qwen3-VL-32B. Compared with our untrained baseline, accuracy improves hugely by 0.066 and the valid response ratio by 0.149, demonstrating improved capability for human-object interaction reasoning. Tab. \ref{tab:handyvqa-category-result} indicates that our method achieves the highest Completion Ratio across all categories and demonstrates superior accuracy in Location, Parts, Action, and Objects.

\noindent\textbf{Efficient orchestration on memory and computation.} As shown in Tab. \ref{tab:overall-main-results}, with our reasoning-action-observation joint agentic training, our agentic system can achieve optimal effectiveness with compact Qwen3-VL-8B orchestrator (16.33 GiB), which saves 73.72\% of memory compared to untrained Qwen3-VL-32B (62.13 GiB). Moreover, our method achieves competitive orchestration efficiency on both Phys-AD (55.45 vs. 74.81) and HanDyVQA (10.88 vs. 81.66) compared with VideoExplorer, while delivering superior performance on both tasks. In addition, without closed-source large MLLM like GPT-4o, our method is practically deployable and scalable without high cost in API purchase, and achieving stronger capability.

\noindent\textbf{Scalable training on compact budgets.} As shown in Fig. \ref{fig:scaling}, the similar effectiveness between Qwen3-VL-4B and 8B of only 0.001 AUROC and 0.006 BERT gap on Phys-AD shows that our method is highly scalable on extremely compact models and can meet compact memory and computation budgets. The result gap between Qwen3-VL-2B and larger models provides minimum of orchestrator scale our agentic system needs. A comparison of orchestrator efficiency shows sufficient inference memory gap between different model scales, while having relatively the same latency for competitive results. The scaling law on HandyVQA dataset is in appendix \S\ref{supp-sec:results}.

\begin{figure*}[t]
    \centering
    \includegraphics[
        width=0.9\textwidth,
        trim={6mm 8mm 6mm 4mm},
        clip
    ]{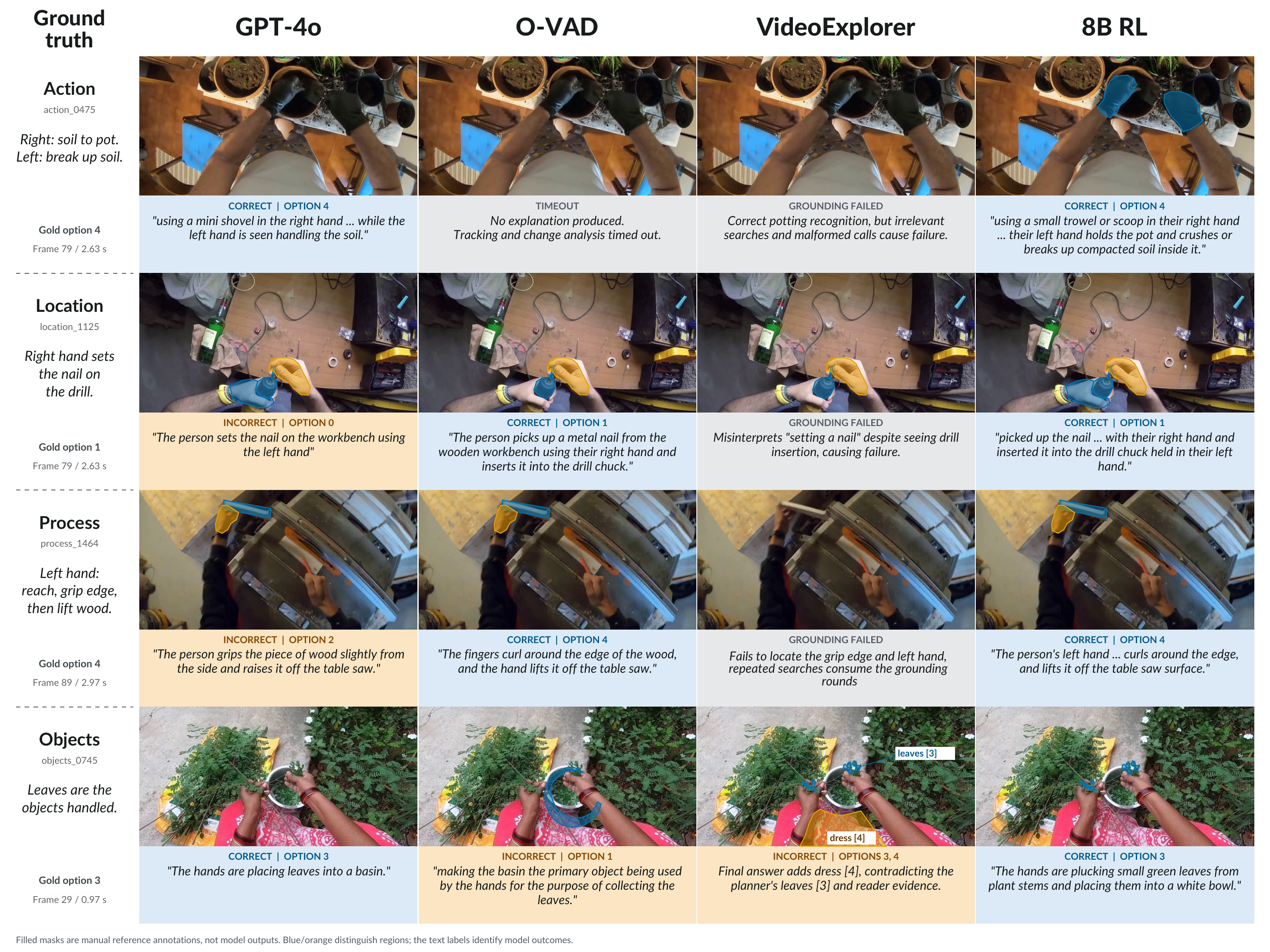}
    \caption{
    Comparison of O-JAT with baseline methods on complex human–object interactions, including breaking up soil, inserting a nail into a drill, lifting wood, and plucking green leaves. Each row shows a representative video frame alongside saved clip-level reports or failure analysis. Correct answers are highlighted in blue, incorrect answers in orange, and failed responses in gray.}
    \vspace{-10pt}
    \label{fig:visualize-handyvqa}
\end{figure*}

\noindent\textbf{Generalizable agentic training.} On OOD subsets, our trained method outperforms its untrained counterpart, achieving average gains of +0.098 AUROC and +0.183 BERT on Phys-AD. This shows the generalizability of our method. Our training not only aligns model with training data, but also equips system with capability to do rigorous visual grounding and reasoning, leading to improved performance on unseen data of same task as well.

\begin{table}[t]
\centering
\caption{Out-of-domain performance on masked Phys-AD subsets.}
\label{tab:physad-ood}

\small
\setlength{\tabcolsep}{3pt}
\renewcommand{\arraystretch}{1.15}

\begin{tabular*}{\columnwidth}{
@{\extracolsep{\fill}}l*{4}{c}@{}
}
\toprule

\multirow{2}{*}{\textbf{OOD Subset}}
& \multicolumn{2}{c}{\textbf{AUROC}$\uparrow$}
& \multicolumn{2}{c}{\textbf{BERT}$\uparrow$} \\

\cmidrule(lr){2-3}
\cmidrule(lr){4-5}

& \textbf{\shortstack{Untrained}}
& \textbf{Ours}
& \textbf{\shortstack{Untrained}}
& \textbf{Ours} \\

\midrule

screw
& 0.528
& \textbf{0.679}
& 0.873
& \textbf{0.967} \\

sticky\_roller
& 0.490
& \textbf{0.534}
& 0.689
& \textbf{0.960} \\

\bottomrule
\end{tabular*}

\vspace{-6pt}

\end{table}

\begin{table}[t]
\centering
\caption{Ablation study on the tool space and agentic training on the Phys-AD dataset.}
\label{tab:ablation-tool-space}
\label{tab:ablation-training}

\small
\setlength{\tabcolsep}{4pt}
\renewcommand{\arraystretch}{1.08}

\begin{tabular*}{\columnwidth}{
@{\extracolsep{\fill}}lcc@{}
}
\toprule

\textbf{Setup} & \textbf{AUROC}$\uparrow$
& \textbf{BERT}$\uparrow$ \\

\midrule

Full
& 0.552 & 0.941 \\

\midrule

w/o Narrator
& 0.549 & 0.940 \\

w/o Object Tracker
& 0.525 & 0.939 \\

w/o Segmenter
& 0.532 & 0.927 \\

\midrule

w/o Orchestrator RL
& 0.513 & 0.938 \\

w/o Orchestrator Training
& 0.508 & 0.946 \\

w/o Tool Enhancement
& 0.480 & 0.780 \\

\bottomrule
\end{tabular*}

\vspace{-8pt}

\end{table}

\begin{figure*}[t]
    \centering
    \includegraphics[
        width=0.93\textwidth,
        trim={6mm 5mm 6mm 5mm},
        clip
    ]{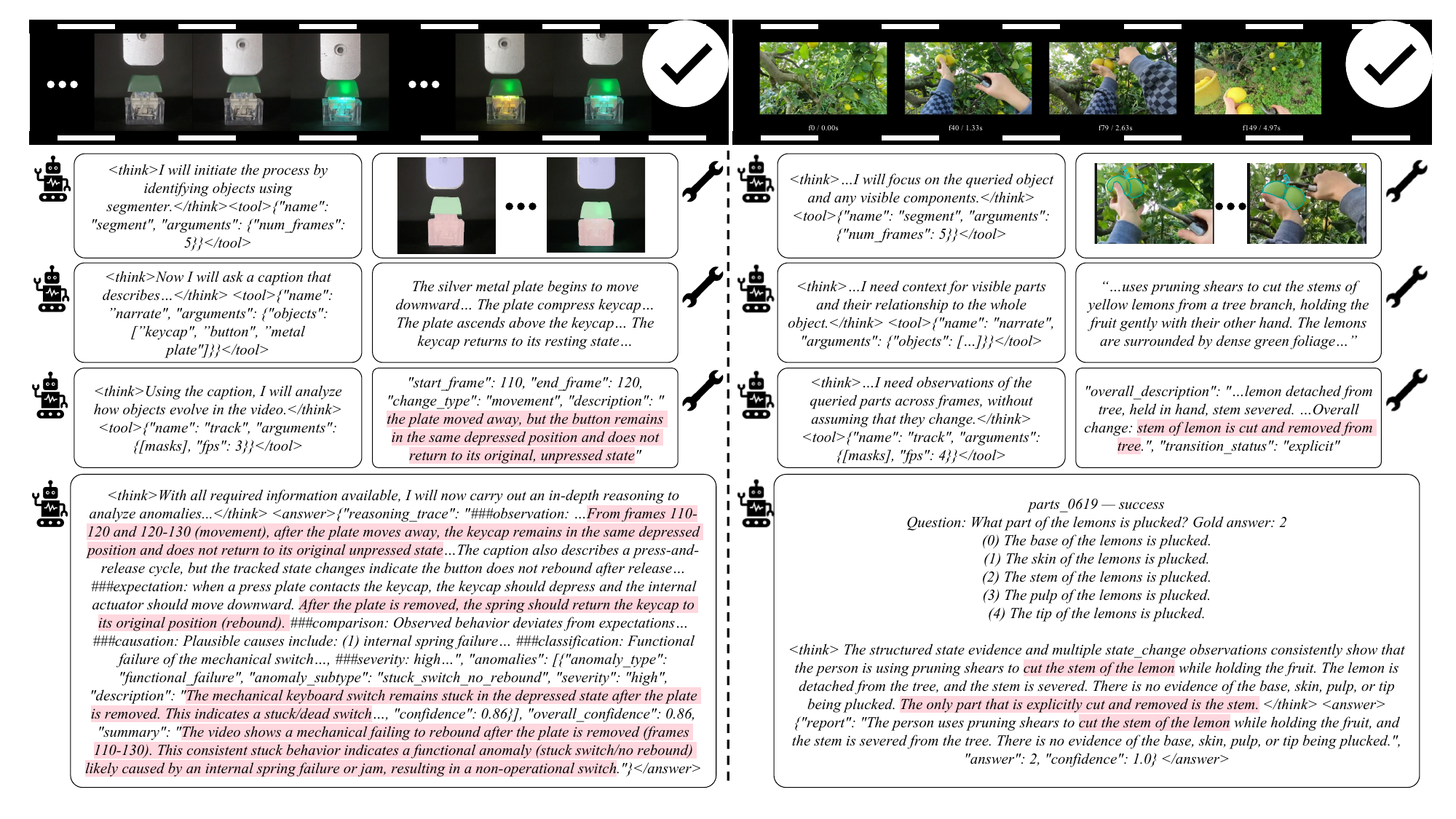}
    \caption{Full examples of our method on Phys-AD (left) and HandyVQA (right). The correct reasonings are in rose. O-JAT can utilize object-centric tools actively and do rigorous visual grounding and reasoning leading to correct conclusion.}
    \vspace{-12pt}
    \label{fig:case-study}
\end{figure*}

\noindent\textbf{Object-centric tool space is indispensable.} As we ablate three object-centric tools on Phys-AD dataset modules by masking out tool return, including segmenter, narrator, and state tracker, the experiment results in Tab. \ref{tab:ablation-tool-space} show different degrees of degradation (drop in AUROC and BERT metrics). Notably, state tracker and segmenter are more crucial for better system performance compared to narrator, causing a substantial gap of AUROC -0.027 and -0.020 respectively. This shows the effectiveness of our agentic system making use of visual grounding for detailed analysis.

\noindent\textbf{Reasoning-action-observation training is critical.} We also did ablation study focusing on our three stage reasoning-action-observation joint agentic training strategy on Phys-AD dataset, including supervised orchestrator and tool enhancement, and orchestrator RL training in Tab. \ref{tab:ablation-training}. Tool observation enhancement is essential as it enables better visual grounding, supported by the result of huge drop in AUROC (from 0.552 to 0.480) and BERT (from 0.941 to 0.780) compared to full system. Orchestrator enhancement and RL training are also beneficial, leading to AUROC difference via improvement of tool call and reasoning capability. Slightly higher BERT score when ablating orchestrator training is because it lacks alignment on reasoning so it extracts answer directly from fine-tuned tracker tool. A comparison of tool space and training ablation emphasizes the importance of our training strategy even further, which causes larger gaps in performance.

\noindent\textbf{O-JAT enables deeper analysis and more expertise.} We conduct detailed case study of methods' reasoning traces and visual grounding evidence. We present interpretation cases of HandyVQA here and leave Phys-AD in appendix \S\ref{supp-sec:results}. As shown in Fig. \ref{fig:visualize-handyvqa} four examples, zero-shot GPT-4o lacks visual groundings and not able to recognize the details of human action. O-VAD has an execution-budget failure and omits revelant objects. VideoExplorer does not identify correct object-of-interest, including left hand and leaves, so it does only shallow analysis. y comparison, O-JAT performs fine-grained scene analysis to identify critical visual evidence, including leaves rather than a dress, the rapidly moving left hand, and grip-edge interactions, which competing methods fail to capture. This shows its high capability of rigorous analysis and domain expertise with the help of object-centric tool space and three-stage agentic training.

\noindent\textbf{Active tool using for grounded reasoning.} We show more detailed agentic reasoning in Fig. \ref{fig:case-study}. On the left, orchestrator called segmenter to identify plate and button, then narrator to generate captions conditioned on them, and state-tracker to detect the movement of plate and the abnormal not returning to original state of button. On the right, the orchestrator uses segmenter to identify lemon and pruning shears, then narrator to describe object interactions, and tracker to analyze their state changes. Based on the collected evidence, the orchestrator correctly identifies the plucking of the lemon stem. This shows after full three-stage training, orchestrator in our method can utilize object-centric visual grounding tools actively for better reasoning.

%% file: sec/5_conclusion.tex
\section{Conclusion}
\label{sec:conclusion}

Our object-centric tool space and reasoning-action-observation joint training solution for agentic system achieves SOTA effectiveness and orchestration efficiency on complex video understanding tasks, including physical anomaly detection and human-object interaction reasoning. This proposes a new paradigm for agentic framework design and training strategy in video understanding, capable of rigorous video analysis, pushing video understanding towards more capable, reliable, and scalable leap.

\vspace{4.8pt}\noindent\textbf{Limitations} First, agentic system is limited by tool qualities. Different tools are partially isolated, leading to possibility of conflict evidence that will mislead orchestrator. This indicates further improvement direction of tool space accuracy and orchestrator's capability in active verification. Second, O-JAT is limited by pre-defined tool space, and we leave wider object-centric tool space design in future work. Third, the reasoning-action-observation joint training is demanding in labeled data and computation resources. More detailed failure cases are in appendix \S\ref{supp-sec:results}.

%% file: sec/X_suppl.tex
\appendix
\clearpage
\setcounter{page}{1}
\maketitlesupplementary

\section{Dataset Configuration}
\label{supp-sec:dataset}

The two datasets we selected for experiment covers two critical aspects of complex video understanding tasks, including Phys-AD focusing on physics grounded video analysis and HanDyVQA focusing on human-object interaction video reasoning. Both of the datasets bridge the gap between existing video understanding methods and physical world cognition for wide range of applications including embodied AI and robotic systems. Moreover, past work in the domain cannot solve these tasks well, as we presented in Tab. \ref{tab:overall-main-results}. To adapt to our agentic system training, we reframe the existing complex video reasoning datasets as follows.

\subsection{Phys-AD}  

\begin{figure}[t]
    \centering
    \includegraphics[width=0.4\textwidth]{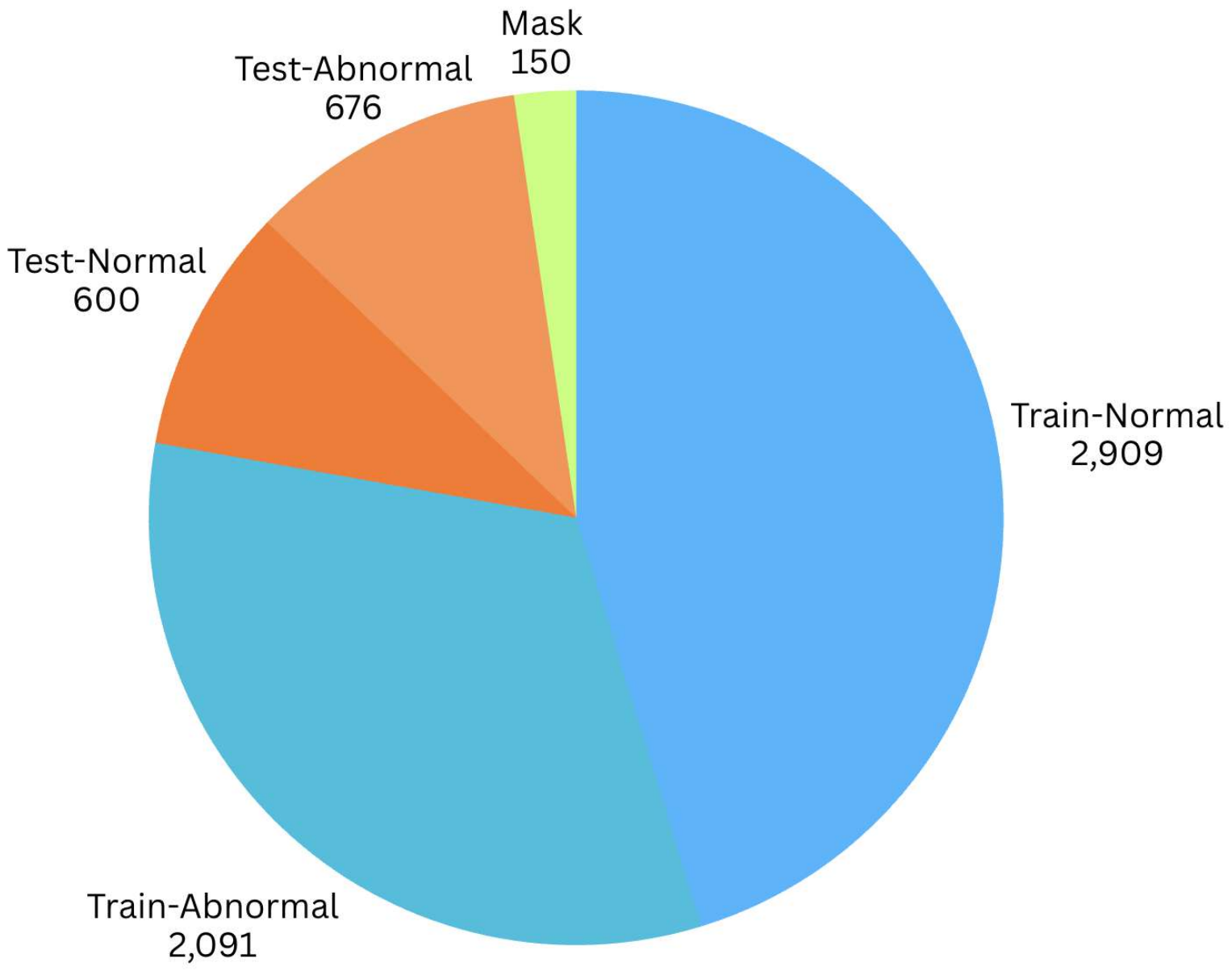}
    \caption{Phys-AD data split statistics.}
    \label{fig:physad-data}
    \vspace{-15pt}
\end{figure}

Phys-AD targets on video anomaly detection. The original dataset set the trainset to contain only normal videos, and testset to contain both normal and abnormal videos. As recent works focus more on MLLM based reasoning and agentic systems, such data split leads to problem in biased training and domain shifting. To bridge this gap, we re-split the data to make both train and test set contain normal and abnormal videos with enforced rules: i) two subsets (objects) are masked out for out-of-distribution (OOD) evaluation, ii) testset contains around 20\% of un-masked data, train set contains around 80\%, iii) testset has close-to-equal split between normal and abnormal videos for each subset, iv) the training data takes the remaining data out of test set. The statistics are shown in Fig. \ref{fig:physad-data}.

\subsection{HanDyVQA}
\begin{figure}
    \centering
    \includegraphics[width=1.0\linewidth]{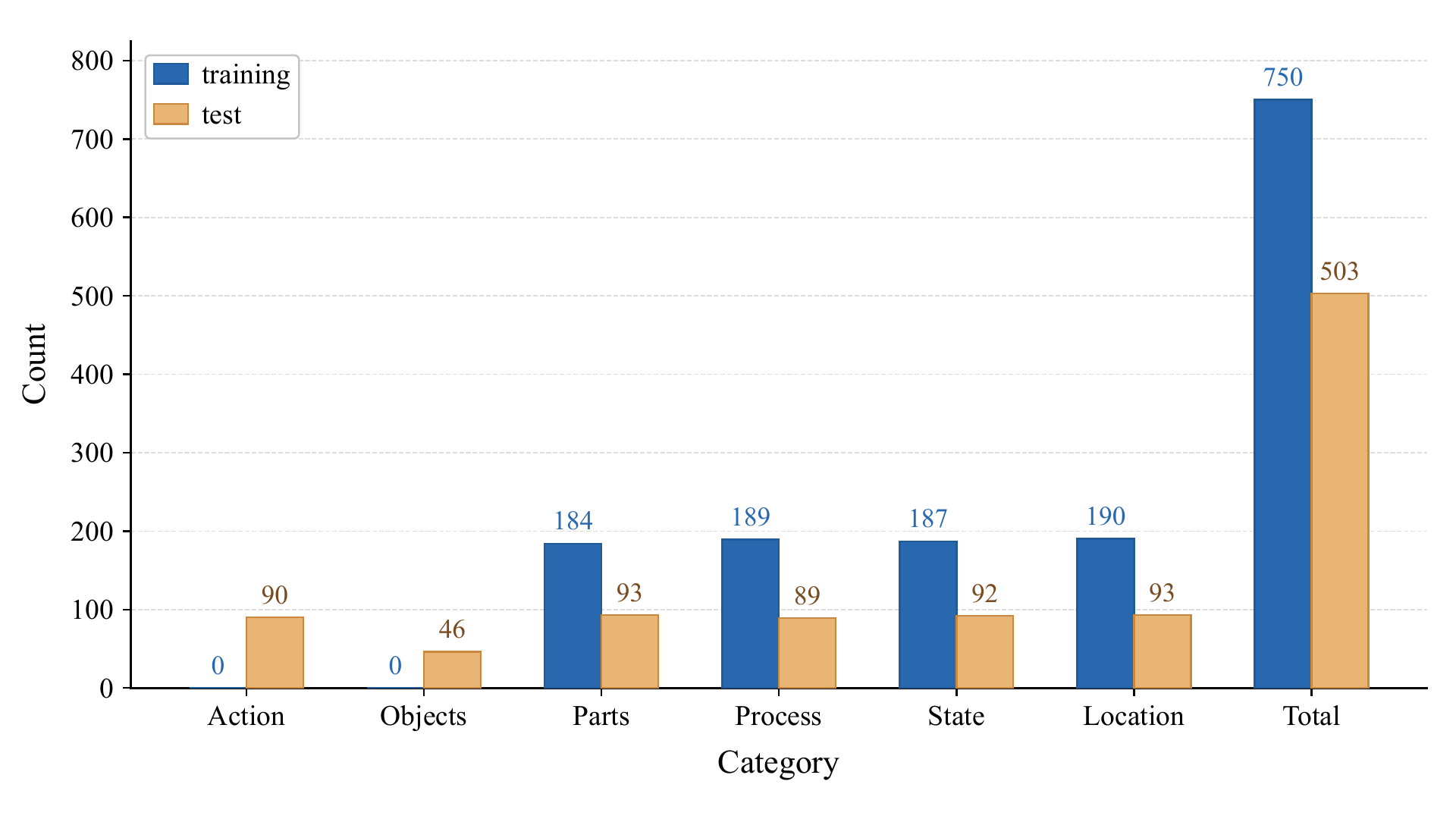}
    \caption{HandyVQA data split statistics}
    \label{fig:handyvqa data}
    \vspace{-10pt}
\end{figure}

HanDyVQA is a benchmark on hand-object interactions. Its training and test sets cover six question categories: Action, Process, Objects, Location, State Change, and Parts. Since the training set and testing set of HandyVQA shared the same Ego4D videos, we re-split the training set to include the training data of Process, State Change, Location, and Objects categories and remove the in-domain/out-of-domain distinction from our evaluation. Due to the large scale of the test set and expensive inference cost, we adopt the predefined validation set for evaluation. Its comparable category distribution to the test set makes it a representative alternative for assessing model performance. All methods are evaluated on the same split to ensure consistent comparisons. The statistics are shown in Fig. \ref{fig:handyvqa data}.

\section{Baseline Details}
\label{supp-sec:baseline}

We present re-implementation for our baselines here. Other unmentioned settings are the same as our main experiment.

\noindent\textbf{Zero-shot MLLM.} Inference is done with original video and simple instruction prompt \S\ref{supp-sec:task-instruction-prompts}. 

\noindent\textbf{ObjectMLLM.} They propose to share latent representation space among video frames, captions, detection boxes and instruction, then the model output is collected on next token generated. We follow their original work to use their released checkpoint Llama3-8B for reasoning, same Llava for caption generation and YOLO model for detection.

\noindent\textbf{O-VAD.} They propose to utilize a fixed pipeline of object recognition, state tracking and final Chain-of-thoughts reasoning. We follow their original work to use same SAM model for segmentation, TubeletGraph prototype for tracking and untrained Qwen3-VL-32B model for reasoning.

\noindent\textbf{VideoAgent.} They propose an agentic framework of tools (captioning, segmentation, visual question answering, and object memory) along with an orchestrator for ReAct style interaction. We retain their released LaViLa captioner, ViCLIP temporal features, RT-DETR detector, and CLIP object representations. We use untrained Qwen3-VL-32B for MLLMs in orchestration and tool space for fair comparison.

\noindent\textbf{VideoExplorer.} They propose a hierarchical agentic framework in which a planner coordinates temporal grounding, video retrieval, visual inspection, and subtitle tools. We retain their released VideoExplorer-Planner-7B checkpoints for orchestration as its action is aligned with their tool space design, and Qwen3-VL-32B visual reader for fair comparison. We set a maximum of five rounds of agentic actions.

\section{Implementation Details}
\label{supp-sec:implement}

We present detailed implementation for our method here.

\subsection{Agentic Framework}

Here we present orchestrator setup and tool interfaces. For our agentic system, to make it practically deployable and low cost, we avoid expensive closed-source models like GPT and use light open-source orchestrator instead. We select Qwen3-VL-8B \cite{bai2025qwen3vltechnicalreport} as orchestrator and use Qwen3-VL-32B for all agentic MLLMs within the tool kits.

\subsubsection{Tool Kits}
\label{sec:tool-kit}

All of our object segmenter, object-conditioned narrator, and object state tracker are implemented as executable functions, with name, arguments and description as interface. We maintain the same tool hyperparameters as O-VAD.

\noindent\textbf{Object segmenter} takes a set of evenly sampled frames $\{\mathcal{F}_t\}_{t=1}^{T}$ as input and applies MLLM together with SAM3 \cite{carion2026sam} to generate an object list $\{O_i\}_{i=1}^{N}$ then corresponding segmentation masks $\{\mathcal{M}_i\}_{i=1}^{N}$. Each mask $\mathcal{M}_i$ is a sequence of frame-wise segmentation masks for object $i$, denoted as $\{\mathbf{M}_{i,t}\}_{t=1}^{T}$. Definition is shown in Eq.~\eqref{eq:segment}, where $\mathcal{T}_{\text{s}}$ denotes the exposed segmenter interface, $N$ is the number of identified objects, $T$ is the number of sampled frames and $n_{\text{scan}}$ is an integer to define how many sampled frames to segment summarized for object list.
\begin{equation}
\label{eq:segment}
    \{O_i, \mathcal{M}_i\}_{i=1}^{N}
    \leftarrow
    \mathcal{T}_{\text{s}}
    \left(
        \{\mathcal{F}_t\}_{t=1}^{T},
        n_{\text{scan}}
    \right)
\end{equation}

Since for HanDyVQA, the question and answer choices are provided in instruction, the object segmenter is adapted to make MLLM select question-related objects into object list $\{O_i\}_{i=1}^{N}$ in addition to pure object identification.

\noindent\textbf{Object-conditioned narrator} takes the evenly sampled frames $\{\mathcal{F}_t\}_{t=1}^{T}$ together with an object list $\{O_i\}_{i=1}^{N}$ as input, and applies an MLLM to generate a caption $C$ that focuses on the specified object names, as shown in Eq.~\eqref{eq:caption}.
\begin{equation}
\label{eq:caption}
    C
    \leftarrow
    \mathcal{T}_{\text{n}}
    \left(
        \{\mathcal{F}_t\}_{t=1}^{T},
        \{O_i\}_{i=1}^{N}
    \right)
\end{equation}

\noindent\textbf{Object state tracker} generates tubelets \cite{sun2025tracking}, which match same objects across frames with segmentation masks, and query MLLM with tubelets for state-change metadata $S$ in text format. By design, the metadata includes object identity, compared frames, and change description. The tool is defined as Eq.~\eqref{eq:tracker}, where $\mu_{\text{fps}}$ is frame sampling frequency.
\begin{equation}
\label{eq:tracker}
    S
    \leftarrow
    \mathcal{T}_{\text{t}}
    \left(
        \{\mathcal{F}_t\}_{t=1}^{T},
        \{O_i, \mathcal{M}_i\}_{i=1}^{N},
        \mu_{\text{fps}}
    \right)
\end{equation}

\subsubsection{Orchestrator}

The action space of orchestrator is defined as $A_k \in \{\mathcal{T}_{\text{s}}, \mathcal{T}_{\text{n}}, \mathcal{T}_{\text{t}}, \text{answer} \}$, including all object-centric tools Eq.~\eqref{eq:segment} ~\eqref{eq:caption} ~\eqref{eq:tracker} and corresponding arguments. The orchestrator is formulated as Eq.~\eqref{eq:orchestrator}, 
\begin{equation}
\label{eq:orchestrator}
    (R_k, A_k)
    \leftarrow
    \mathcal{O}
    \left(
        \{\mathcal{F}_t\}_{t=1}^{T},
        H_k
    \right)
\end{equation}
where at step $k$, orchestrator has access to accumulated interaction history $H_k$, and generate current step reasoning $R_k$ and action $A_k$. The history is accumulated via appending new reasoning, action and observation $Z_k \in \{\{O_i, \mathcal{M}_i\}_{i=1}^{N}, C, S\}$, and is initialized with video sampled frames and question as Eq.~\eqref{eq:history}.
\begin{equation}
\label{eq:history}
    H_{k+1}
    =
    H_k
    +
    [R_k, A_k, Z_k], \; H_{0} = \{Q, \{\mathcal{F}_t\}_{t=1}^{T}\}
\end{equation}
The system prompts is designed as \S\ref{supp-sec:orchestrator-system-prompt} for orchestrator.

\begin{figure*}[t]
    \centering
    \includegraphics[
        width=0.9\textwidth,
        trim={4mm 6mm 5mm 6mm},
        clip
    ]{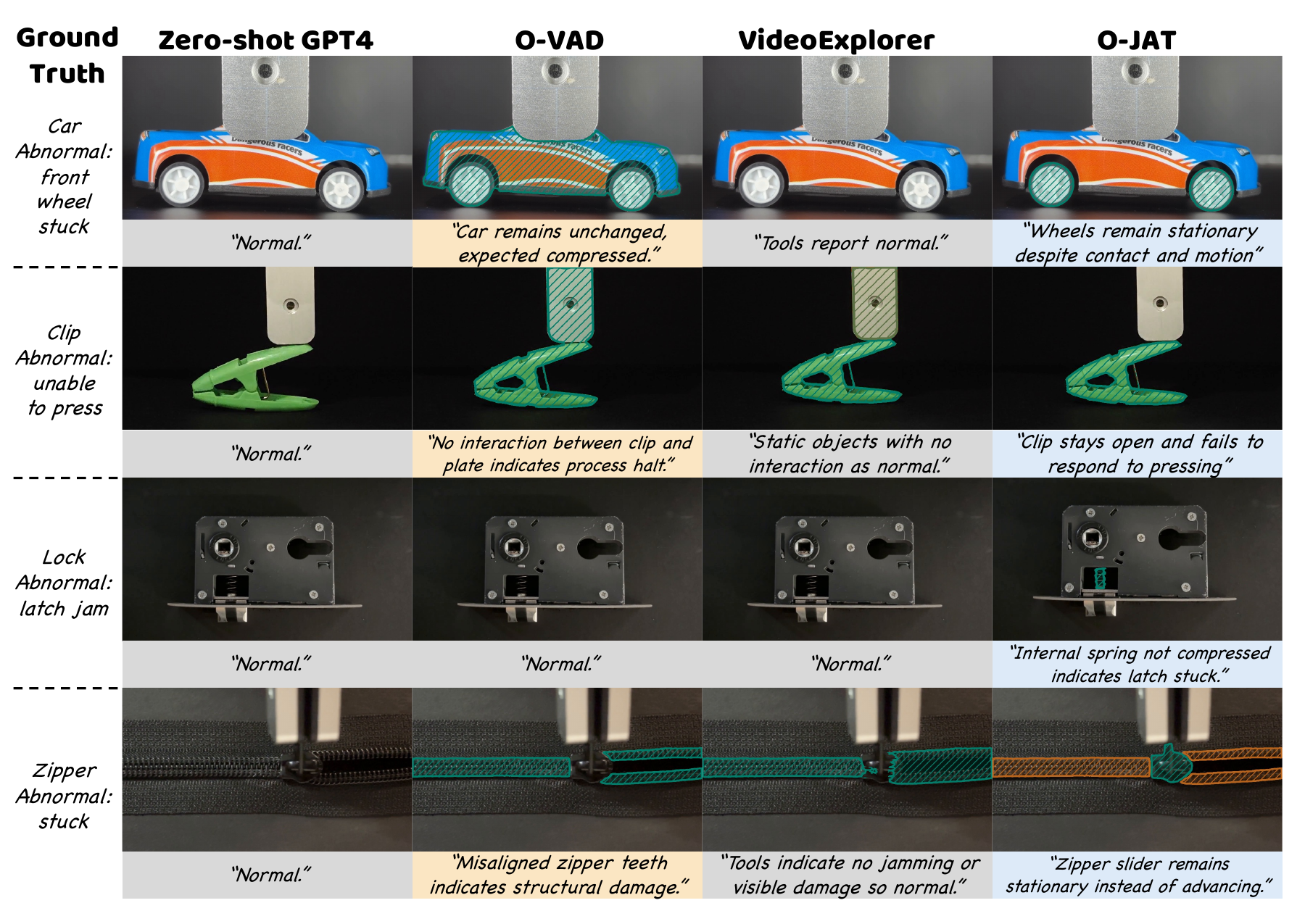}
    \caption{Interpretation in physical anomaly detection. O-JAT can do rigorous analysis on objects including wheels of car when contact ground, clip when pressed, spring when latch is rotated and zipper slider when advances. The reasoning trace and visual grounding masks are shown, with correct physical anomaly detection in blue, correct answer plus wrong reasoning in orange and wrong answer in gray.}
    \vspace{-10pt}
    \label{fig:visualize-physad}
\end{figure*}

\subsection{Data Synthesis}

When formatting our SFT data, the orchestrator's reasoning trace is enclosed by \texttt{<think>} and \texttt{</think>}, tool invocations by \texttt{<tool>} and \texttt{</tool>}, tool-call results by \texttt{<information>} and \texttt{</information>}, and final response by \texttt{<answer>} and \texttt{</answer>}. The interaction history is represented as a list of all past turns. The resulting agentic SFT data is templated as:

\begin{tcolorbox}[
    breakable,
    title={SFT Data Example},
    colback=gray!5,
    colframe=gray!45,
    boxrule=0.5pt,
    arc=1mm,
    left=1.5mm,
    right=1.5mm,
    top=1mm,
    bottom=1mm
]
\begin{lstlisting}[
    basicstyle=\ttfamily\footnotesize,
    breaklines=true,
    columns=fullflexible
]
{
  "system":      {system prompt},
  "instruction": {task},
  "input":       {video},
  "history": [
    [
      <think>...</think> <tool>{'name':'segment', 'arguments':[...]}</tool>,
      <information>...</information>
    ],
    [
      <think>...</think> <tool>{'name':'narrate', 'arguments':[...]}</tool>,
      <information>...</information>
    ],
    [
      <think>...</think> <tool>{'name':'track', 'arguments':[...]}</tool>,
      <information>...</information>
    ]
  ],
  "output":
    "<think>...</think> <answer>...</answer>"
}
\end{lstlisting}
\end{tcolorbox}

We utilize GPT-4.1 \cite{openai2024gpt4technicalreport} as the teacher model for collecting high-quality interaction trajectories. For Phys-AD, the final answer step goes through a guided six-step reasoning, including what is observed from the video, what is expected normal scene, a comparison between observation and expectation, what causes such difference, how to classify if abnormal and how severe is the anomaly. For HanDy-VQA, since data cover multiple categories, we do not give explicit pre-defined steps for reasoning guidance. We set a retry limit of 3 and accept data that has correct exact-match answer and over 0.75 semantic score (BERT score for Phys-AD, LLM-as-Judge score for HanDyVQA).

\subsection{Agentic Training} 

\noindent\textbf{Orchestrator enhancement} is done with full fine-tuning in BF16 precision, using completion-only cross-entropy loss function. The video input is re-sampled into one frame per 25 frames. Our SFT contains 3 epochs, gradient accumulation of 8, with AdamW optimizer. The Phys-AD and HanDyVQA experiments were conducted on one NVIDIA H200 GPU and two NVIDIA H100 GPUs, respectively, with total runtimes of approximately 9 and 3 hours.

\noindent\textbf{Tool enhancement} is done with LoRA \cite{hu2022lora} fine-tuning on tracking tool MLLM, with LoRA rank 32, alpha 64, dropout of 0.05 and targetting on all projection layers, in FP32 adapter precision. The video is sampled into 8 evenly spaced frames. Our tool enhancement contains 2 epochs, gradient accumulation of 8, with AdamW optimizer. The experiment is done on one H200 GPU, around 7 hours total running time. The object state tracker takes prompt \S\ref{supp-sec:track-tool-prompt} as input. Other tools are frozen without further training, including object segmenter and object-conditioned narrator.

\begin{table*}[t]
\centering
\caption{Evaluation rubric for human evaluation guidance. Higher scores and lower rank indicate better quality.}
\label{tab:human-evaluation-rubric}

\small
\setlength{\tabcolsep}{6pt}
\renewcommand{\arraystretch}{1.2}

\begin{tabularx}{\textwidth}{
    >{\centering\arraybackslash}p{2.3cm}
    >{\raggedright\arraybackslash}p{0.8cm}
    X
    >{\centering\arraybackslash}p{1.2cm}
}
\toprule
\textbf{Section}
& \textbf{ID}
& \textbf{Dimension \& Description}
& \textbf{Scale} \\
\midrule

\multirow{3}{*}{Correctness}
& Q1
& \textbf{Answer score.}
Does the report agree with the ground-truth answer?
& 1--5 \\

& Q2
& \textbf{Object identification.}
Does the report identify and analyze all objects of interest?
& 1--5 \\

& Q3
& \textbf{Temporal tracking.}
Does the report precisely describe objects' motions across frames?
& 1--5 \\

\midrule

\multirow{3}{*}{Explanation}
& Q4
& \textbf{Faithfulness.}
Is the report supported by observable video content?
& 1--5 \\

& Q5
& \textbf{Completeness.}
Does the report address the instruction and cover all evidence?
& 1--5 \\

& Q6
& \textbf{Coherent reasoning.}
Is the reasoning logically sound and causally coherent?
& 1--5 \\

\midrule

\multirow{2}{*}{Summary}
& Q7
& \textbf{Final score.}
An overall quality judgment based on all criteria.
& 1--5 \\

& Q8
& \textbf{Final ranking.}
At which place is current report compared to others.
& 1-4 \\

\bottomrule
\end{tabularx}
\end{table*}

\noindent\textbf{Orchestrator RL} is done with full fine-tuning in BF16 precision, using GRPO algorithm with symmetric clipping of 0.2 and KL coefficient of 0.01. The training is done upon the orchestrator SFT final checkpoint. Since SFT final checkpoint can already call tool in correct format and order, we set each epoch containing 70\% answer round and 30\% tool call round training samples. For the final-answer reward $r_{\text{m}}\in[0,1]$, we employ BERT score to evaluate semantic similarity on Phys-AD and an LLM-Judge score \S\ref{supp-sec:llm-judge-prompt} computed by Qwen3-VL-32B on HanDyVQA. Our RL contains 2 epochs, 8 rollouts for each sample, gradient accumulation of 32, with AdamW optimizer. The Phys-AD and HanDyVQA experiments were conducted on one NVIDIA H200 GPU and six NVIDIA H100 GPUs, respectively, with total runtimes of approximately 19 and 4 hours.

During evaluation, inference on Phys-AD and HanDyVQA is performed using four NVIDIA A40 GPUs and four NVIDIA H200 GPUs, respectively.

\section{Detailed Results}
\label{supp-sec:results}

We include more detailed experiment results here.

\subsection{Interpretation cases of Phys-AD}

Here we show interpretation cases of Phys-AD. As shown in Fig. \ref{fig:visualize-physad} four examples, zero-shot GPT-4o lacks visual groundings and not able to recognize the details of human action. O-VAD omits revelant objects and lack physics expertise for correct reasoning path without training. VideoExplorer does not identify correct object-of-interest so does only shallow analysis, ignoring main objects like car and latch spring. By comparison, O-JAT can do in-depth decomposition of the scene to get accurate object-of-interest, including wheels instead of car, spring within the lock and slider interacting with zipper, that other methods can not. This shows its high capability of rigorous analysis and domain expertise with the help of object-centric tool space and three-stage agentic training.

\subsection{Model scaling analysis on HanDyVQA}
\begin{figure}[t]
    \centering
    \includegraphics[
        width=0.47\textwidth,
        trim={12mm 44mm 10mm 7mm},
        clip
    ]{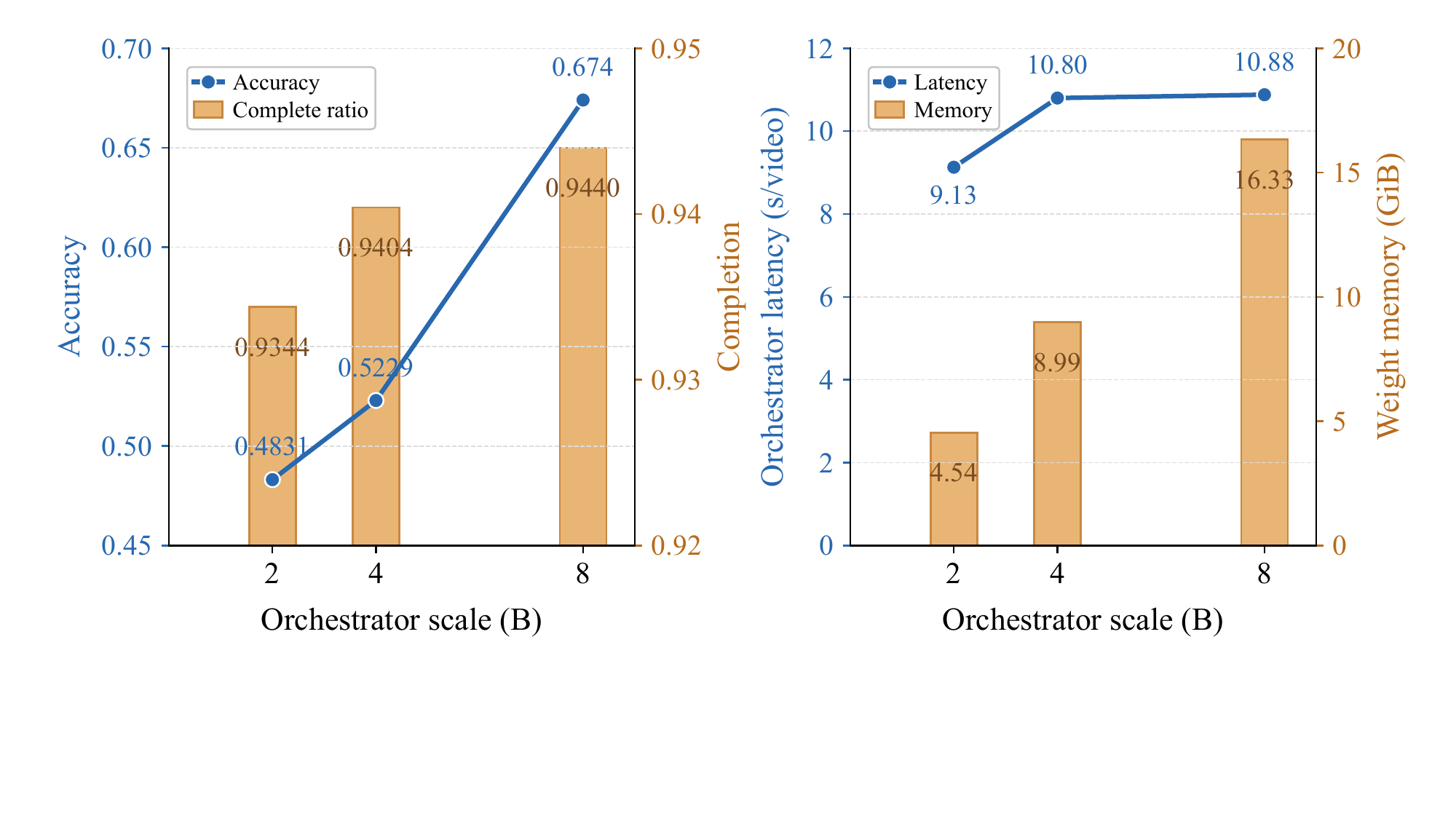}
    \caption{Comparison of different orchestrator model scales, including effectiveness (left) and efficiency (right) on HanDyVQA.}
    \vspace{-10pt}
    \label{fig:scaling_h}
\end{figure}

As shown in Fig. \ref{fig:scaling_h}, increasing the model size from 2B to 4B and 8B improves accuracy from 0.4831 to 0.5229 and 0.674 in HanDyVQA, respectively, while the completion ratio remains relatively stable (0.9344–0.9440). Meanwhile, orchestrator latency increases moderately from 9.13 to 10.88 s/video, whereas weight memory grows from 4.54 to 16.33 GiB. Notably, scaling from 4B to 8B yields a +15.1 accuracy improvement with only 0.08 s per video additional orchestration latency, demonstrating the effectiveness of larger orchestrators in improving reasoning performance with limited latency overhead.

\subsection{Human Evaluation}

To assess the actual usefulness of different video understanding methods on video analysis assistance beyond automated metrics, we conduct human evaluation study with 7 domain experts (graduate researchers with computer vision or robotics experience). Each evaluator independently reviews reports generated by four methods, including Zero-shot GPT-4.1, O-VAD, VideoExplorer and O-JAT. 5 randomly sampled cases from HanDyVQA spanning 5 different categories and 5 randomly sampled cases from Phys-AD spanning 5 different objects are used for evaluation, with reports anonymized and randomly shuffled to prevent bias.

\begin{table*}[t]
\centering
\caption{Human evaluation and LLM-as-Judge of report quality across correctness, explanation, and summary. V-E denotes VideoExplorer.}
\label{tab:human-llm-evaluation}

\small
\setlength{\tabcolsep}{2pt}
\renewcommand{\arraystretch}{1.15}

\begin{tabular}{
>{\centering\arraybackslash}p{\dimexpr0.10\textwidth-2\tabcolsep\relax}
>{\raggedright\arraybackslash}p{\dimexpr0.21\textwidth-2\tabcolsep\relax}
*{8}{>{\centering\arraybackslash}p{\dimexpr0.085\textwidth-2\tabcolsep\relax}}
}
\toprule

&
& \multicolumn{4}{c}{\textbf{Human Evaluation}}
& \multicolumn{4}{c}{\textbf{LLM-as-Judge}} \\

\cmidrule(lr){3-6}
\cmidrule(lr){7-10}

\textbf{Part}
& \textbf{Dimension}
& \textbf{GPT-4o}
& \textbf{O-VAD}
& \textbf{V-E}
& \textbf{O-JAT}
& \textbf{GPT-4o}
& \textbf{O-VAD}
& \textbf{V-E}
& \textbf{O-JAT} \\

\midrule

\multirow{3}{*}{Corr.}
& Q1. Answer score
& 2.66 & 3.87 & 2.61 & \textbf{4.64}
& 2.60 & 3.50 & 1.80 & \textbf{4.80} \\

& Q2. Object identification
& 2.44 & 4.23 & 3.36 & \textbf{4.70}
& 3.00 & 4.90 & 3.20 & \textbf{5.00} \\

& Q3. Temporal tracking
& 1.94 & 3.76 & 2.89 & \textbf{4.69}
& 2.30 & 4.50 & 2.20 & \textbf{4.90} \\

\cmidrule(lr){2-6}
\cmidrule(lr){7-10}

& \textit{Correctness avg.}
& 2.35 & 3.95 & 2.95 & \textbf{4.68}
& 2.60 & 4.30 & 2.40 & \textbf{4.90} \\

\midrule

\multirow{3}{*}{Expl.}
& Q4. Faithfulness
& 2.49 & 3.76 & 2.74 & \textbf{4.56}
& 3.00 & 4.20 & 2.40 & \textbf{5.00} \\

& Q5. Completeness
& 1.83 & 3.81 & 3.07 & \textbf{4.69}
& 2.30 & 3.90 & 2.20 & \textbf{4.80} \\

& Q6. Coherent reasoning
& 2.17 & 3.71 & 2.81 & \textbf{4.63}
& 2.60 & 4.00 & 2.40 & \textbf{4.90} \\

\cmidrule(lr){2-6}
\cmidrule(lr){7-10}

& \textit{Explanation avg.}
& 2.16 & 3.76 & 2.88 & \textbf{4.62}
& 2.60 & 4.00 & 2.30 & \textbf{4.90} \\

\midrule

Sum.
& Q7. Final score
& 2.14 & 3.66 & 2.67 & \textbf{4.56}
& 2.60 & 3.90 & 2.20 & \textbf{4.90} \\

\bottomrule
\end{tabular}
\end{table*}

\subsubsection{Questionnaire} For each report on each case the questionnaire instruct the evaluator to firstly watch the video and remember the ground-truth answer, then evaluate the four anonymous answers from 8 questions listed in Tab. \ref{tab:human-evaluation-rubric}. Section 1 (Q1-Q3) measures the correctness of reports, including a comparison to ground-truth answer, a check on the task related objects are identified from the video and a reflection upon whether the temporal video contents are consistent with human understanding. Section 2 (Q4-Q6) measures the explanation of the reports, including whether the descriptions are fully grounded without hallucination, whether all aspects of video and task is discussed about and whether the reasoning is plausible according to human logic and causality. Finally, section 3 (Q7-Q8) requires an overall rating and ranking.

\subsubsection{Result}

\noindent\textbf{O-JAT is most preferred by human evaluators.} As shown in Tab. \ref{tab:human-llm-evaluation}, O-JAT scores the highest overall (4.56) given by human experts, surpassing GPT-4o (+2.42), O-VAD (+0.90) and VideoExplorer (+1.89). Besides, human experts has 74.29\% of the time ranking O-JAT the first place, with a mean rank of 1.40, showing O-JAT's overall strong capability in solving physics based video anomaly detection and human-object interaction understanding tasks.

\noindent\textbf{Best in both correctness and explanation.} For correctness, O-JAT gives most answers correct, including identifying objects of interest and tracking overtime, with huge gap compared to other methods, including GPT-4o (+2.33), O-VAD (+0.73) and VideoExplorer (+1.73). For explanation, O-JAT achieves equally frontier results, able to give faithful analysis, complete evidence acquisition and coherent reasoning, leading to highest average rating compared to GPT-4o (+2.46), O-VAD (+0.86), and VideoExplorer (+1.74). This reveals that our object-centric tool space and three-stage agentic training improve its video understanding capability from all aspects, making it reliable for real usage.

\subsection{LLM-as-Judge}

To scale the human evaluation, we conduct LLM-as-judge following the same criteria listed in Tab. \ref{tab:human-evaluation-rubric} except ranking, as report-wise prompting is applied, on the same 10 cases. We use GPT-4.1 as the judge model with prompt \S\ref{supp-sec:llm-judge-prompt}.

\noindent\textbf{O-JAT is most preferred by rule-based LLM judge.} As shown in Tab. \ref{tab:human-llm-evaluation}, LLM judge gives highest final score conditioning on all aspects for O-JAT with huge gap compared to other methods, including GPT-4o (+2.30), O-VAD (+1.00) and VideoExplorer (+2.50). This shows O-JAT can meet the rules of all aspects and have the best overall quality.

\noindent\textbf{Consistent results in both correctness and explanation.} A detailed comparison between human evaluation and LLM-as-judge in Tab. \ref{tab:human-llm-evaluation} shows that O-JAT is consistently preferred by ruled-based LLM check, scoring the highest on both correctness and explanation. This support the effectiveness of our method further. The small difference between actual scores suggest that human evaluation gives closer analysis and more diverse preference, leading to stricter ratings. Overall LLM-as-Judge can be a scalable alternative for qualitative evaluation.

% Required packages:
% \usepackage{booktabs,array,multirow,graphicx}

\subsection{Failure Cases}

\begin{figure*}[t]
    \centering
    \includegraphics[
        width=\textwidth,
        trim={6mm 5mm 6mm 5mm},
        clip
    ]{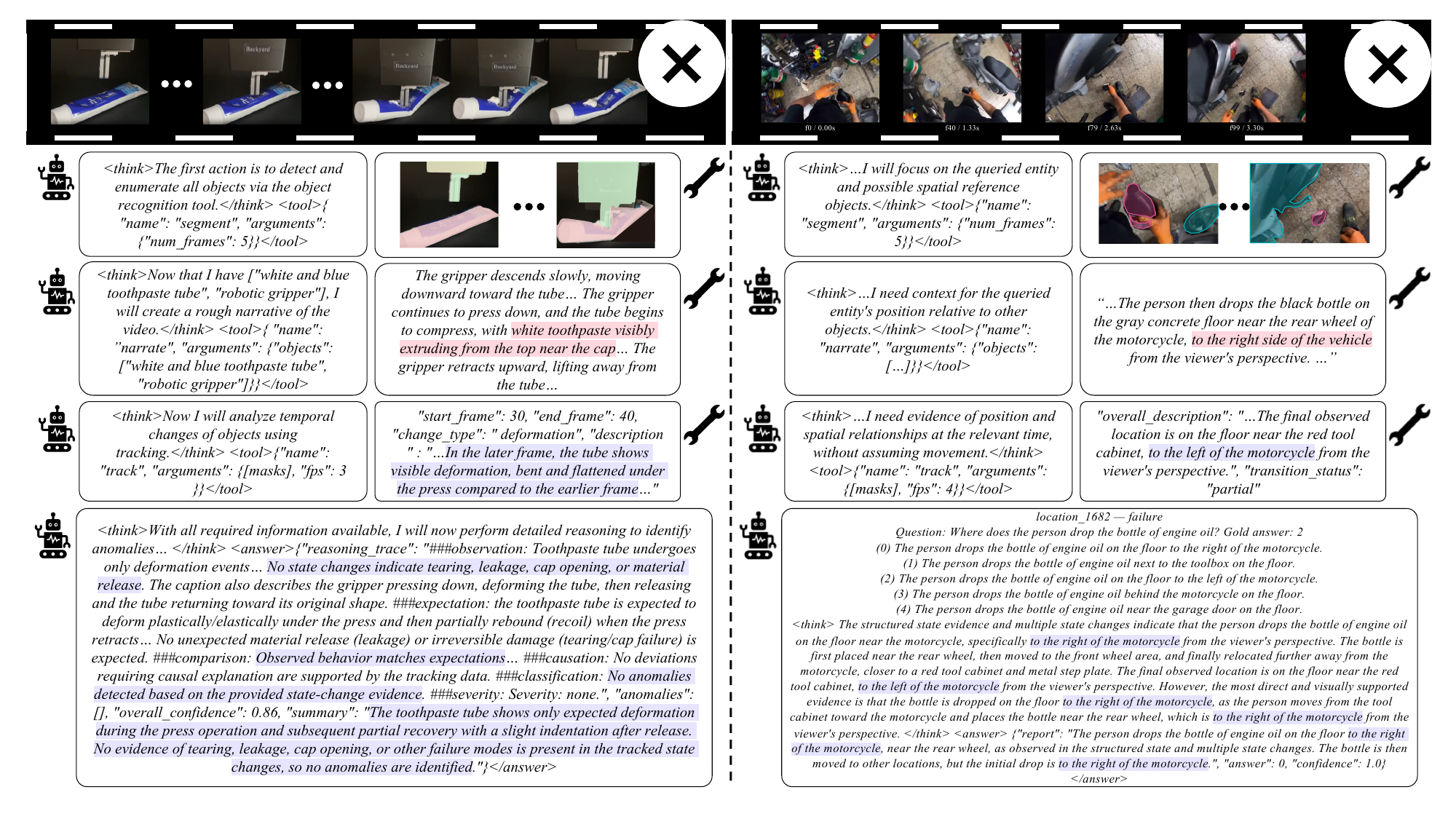}
    \caption{Failure cases of O-JAT on Phys-AD (left) and HandyVQA (right), with correct reasonings in rose and misleading ones in purple. O-JAT can be limited by tool capability, misled by conflict evidence from different tools.}
    \vspace{-10pt}
    \label{fig:failure-cases}
\end{figure*}

We show examples of failure cases in Fig. \ref{fig:failure-cases}. In the left example for toothpaste leakage anomaly detection, orchestrator correctly calls tools of segmenter, narrator and tracker sequentially. However, the evidence from narrator shows toothpaste extruding while that from tracker shows only deformation. Such conflict evidence misleads the orchestrator to wrongly claim the video as normal, missing the anomaly of toothpaste leakage. In the right-hand case, the orchestrator sequentially uses the segmenter, narrator, and tracker to gather evidence about the location of the engine oil bottle. However, the narrator and tracker provide conflicting observations: the narrator places the bottle on the right, while the tracker places it on the left. The orchestrator fails to resolve this inconsistency, leading to an incorrect final answer. This indicates further improvement direction of tool space accuracy and orchestrator's capability in active verification.

\section{MLLM Prompts}
\label{supp-sec:prompts}

We present detailed prompts used here.

\subsection{Orchestrator System Prompt}
\label{supp-sec:orchestrator-system-prompt}

\begin{promptbox}[Orchestrator System Prompt]
\begin{lstlisting}[
    basicstyle=\ttfamily\footnotesize,
    breaklines=true,
    columns=fullflexible,
    keepspaces=true,
    showstringspaces=false
]
Answer the given question. 
You must conduct reasoning inside <think> and </think> first every time given chat history. 
After reasoning, if you find you lack some knowledge, you can call a tool from [segment, narrate, track] by <tool> query </tool> and it will return the information between <information> and </information>. 
You can use tools with a maximum of 5 rounds. If you find no further external knowledge needed, you can provide the answer inside <answer> and </answer> after another thinking.

The tools you can use are:
{
    "name": "segment",
    "description": "Use this tool to identify objects of interest in the video.",
    "arguments": {
        "type": "object",
        "properties": {
            "num_frames": {
                "type": "int",
                "description": "Number of frames to sample for most complete object recognition."
            }
        },
        "required": ["num_frames"]
    }
}
{
    "name": "narrate",
    "description": "Use this tool to get rough scene description.",
    "arguments": {
        "type": "object",
        "properties": {
            "objects": {
                "type": "list",
                "description": "A list of all object name strings."
            }
        },
        "required": ["objects"]
    }
}
{
    "name": "track",
    "description": "Use this tool to track object state changes across frames in the video.",
    "arguments": {
        "type": "object",
        "properties": {
            "fps": {
                "type": "int",
                "description": "Number of frames per second for state comparison, within range 2-10."
            }
        },
        "required": ["fps"]
    }
}

For example, if you want to follow a pipeline of object segmentation, captioning, and tracking, you can use the following tool:
<tool>
{
    "name": "segment",
    "arguments": {
        "num_frames": 5
    }
}
</tool>

<tool>
{
    "name": "narrate",
    "arguments": {
        "objects": ["robotic gripper", "ball"]
    }
}
</tool>

<tool>
{
    "name": "track",
    "arguments": {
        "fps": 3
    }
}
</tool>

If you want to give the final answer, follow the instruction to give your answer in JSON format:
<answer>
Your answer in JSON format
</answer>

IMPORTANT: You should always think before giving an action, i.e., calling a tool or providing the answer. You can call multiple tools in multiple rounds, with each round containing either a thinking with a tool call, or a thinking with an answer. In each round, your response should ONLY be quoted by <think> & <tool>, or <think> & <answer>. DO NOT generate <information> as it should be provided by the environment.
\end{lstlisting}
\end{promptbox}

\subsection{Tool Prompt}
\label{supp-sec:track-tool-prompt}

\begin{promptbox}[Segment Tool Prompt]
\begin{lstlisting}[
    basicstyle=\ttfamily\footnotesize,
    breaklines=true,
    columns=fullflexible,
    keepspaces=true,
    showstringspaces=false
]
Analyze this image and list ALL distinct objects/items visible.

For each object, provide a SHORT, SPECIFIC description that could be used to identify it.
Focus on:
- Main objects (not background elements)
- Objects that could be tracked in a video
- Use specific descriptions (e.g., "red apple" not just "fruit")

Return ONLY a JSON array of object descriptions, nothing else.
Example format: ["red apple being cut", "kitchen knife with black handle", "green cutting board", "whole red apple"]

Be specific and descriptive. List each distinct object separately.
\end{lstlisting}
\end{promptbox}

\begin{promptbox}[Object Selection Prompt]
\begin{lstlisting}[
    basicstyle=\ttfamily\footnotesize,
    breaklines=true,
    columns=fullflexible,
    keepspaces=true,
    showstringspaces=false
]
Inspect the sampled video frames and select only visible objects needed to answer the question. Include relevant hands, manipulated objects, tools, and reference objects needed for spatial or comparative reasoning. Omit unrelated background items. 
Question/options guide attention; they are not evidence that an object exists. Do not choose an answer or invent objects mentioned only in the options. 
The inventory is a fallible first-frame recognition result: verify each selected target against the visible frames. Select from this inventory by its zero-based index; do not invent indices, rename targets, or select duplicate entries. Use the smallest sufficient set for answering the question, retaining reference objects when needed. 

Return ONLY a JSON object with exactly these fields: {"scene_description":"Brief visible scene", "selected_objects":[{"inventory_index":0,"reason":"Why this visible entity is needed"}]}. Return selected_objects=[] if no listed target is visibly relevant.
\end{lstlisting}
\end{promptbox}

\begin{promptbox}[Narrate Tool Prompt]
\begin{lstlisting}[
    basicstyle=\ttfamily\footnotesize,
    breaklines=true,
    columns=fullflexible,
    keepspaces=true,
    showstringspaces=false
]
You receive a sequence of frames sampled uniformly from a video and a list of detected objects. Your job is to describe the video content with temporal precision.

Please provide a detailed TEMPORAL CAPTION describing what happens across these frames.
Requirements:
- Use description tune (firstly, then, after that, ...) and do NOT use detailed frame id.
- Focus on the detected objects and how they interact or change state over time.

Respond using EXACTLY this format:
<CAPTION>
[Your detailed temporal caption here]
</CAPTION>
\end{lstlisting}
\end{promptbox}

\begin{promptbox}[Track Tool Prompt]
\begin{lstlisting}[
    basicstyle=\ttfamily\footnotesize,
    breaklines=true,
    columns=fullflexible,
    keepspaces=true,
    showstringspaces=false
]
DETECTED OBJECTS:
{objects}

Analyze the sampled frames and produce the object-centric state changes.
Output a single JSON object inside <state> ... </state> with this schema:
{{
  "state_changes": [
    {{
      "obj_id": "id",
      "obj_name": "name",
      "start_frame": int,
      "end_frame": int,
      "change_type": "deformation/material_release/surface_change/motion/contact/...",
      "description": "what changed, grounded in the frames",
      "severity": "none/slight/moderate/severe"
    }}
  ],
  "identified_events": ["short natural-language event descriptions in temporal order"]
}}
If no object changes state, return "state_changes": [] and summarize the static scene in "identified_events".
\end{lstlisting}
\end{promptbox}

\subsection{Task Instruction Prompts}
\label{supp-sec:task-instruction-prompts}

\begin{promptbox}[Phys-AD Task]
\begin{lstlisting}[
    basicstyle=\ttfamily\footnotesize,
    breaklines=true,
    columns=fullflexible,
    keepspaces=true,
    showstringspaces=false
]
You are an expert anomaly detection system for industrial processes.
You are given the video to be analyzed.
Your role is to fully analyze all aspects of anomalies.
Output your answer as JSON:
{{
  "reasoning_trace": "",
  "anomalies": [
    {{
      "anomaly_type": "your chosen type (free-form)",
      "anomaly_subtype": "your chosen subtype (free-form)",
      "severity": "none/low/medium/high/critical",
      "description": "...",
      "start_frame": int,
      "end_frame": int,
      "confidence": 0.0-1.0
    }}
  ],
  "overall_confidence": 0.0-1.0,
  "summary": "one paragraph anomaly summary"
}}
\end{lstlisting}
\end{promptbox}

\begin{promptbox}[HandyVQA Task]
\begin{lstlisting}[
    basicstyle=\ttfamily\footnotesize,
    breaklines=true,
    columns=fullflexible,
    keepspaces=true,
    showstringspaces=false
]
Use visible evidence and supplied observations. The question and answer options guide attention. They are not visual evidence. 
Do not invent objects, states, motions, interactions, or temporal relations. Preserve uncertainty. Do not assume that similar objects must have identical states.
Answer the multiple-choice video question using the grounding, structured state evidence, and visible frames. 
Return exactly as JSON:
{"report": 
    "Concise factual evidence report", 
    "answer": null, 
    "confidence": 0.0-1.0}.
Answer is one zero-based option index, or null if evidence is insufficient.
{"question": "<question text>", "options": ["<option 0>", "<option 1>", "..."]}

\end{lstlisting}
\end{promptbox}

\subsection{LLM Judge Prompt}
\label{supp-sec:llm-judge-prompt}

\begin{promptbox}[Prompt for LLM Judge in HanDyVQA RL]
\begin{lstlisting}[
    basicstyle=\ttfamily\footnotesize,
    breaklines=true,
    columns=fullflexible,
    keepspaces=true,
    showstringspaces=false
]
You are evaluating how well a generated video report supports a ground-truth answer.

Given a question, its answer options, the ground-truth answer, and a generated report, assess the strength of the report's textual evidence.

Evaluation criteria:
1. Semantic correctness: Does the report agree with the ground-truth answer? Accept paraphrases and equivalent descriptions.
2. Information completeness: Does the report contain the essential objects, actions, states, and relationships needed to support the answer?
3. Option discrimination: Does the report distinguish the ground-truth answer from other answer options?

Consider missing evidence, contradictions, and differences between attempted and completed actions. Do not infer facts that are absent from the report. If several answers are accepted, do not treat the other accepted answers as incorrect.

Assign an overall support score between 0 and 1:
1.00 - Complete support.
0.75 - Strong support with some uncertainty.
0.50 - Partial support; alternatives remain plausible.
0.25 - Relevant information but little support.
0.00 - No support or an essential contradiction.

Intermediate scores are allowed. The overall score is judged independently of the three diagnostic scores.

Return only a JSON object with these fields:
{
  "score": 0.00,
  "semantic_correctness": 0.00,
  "information_completeness": 0.00,
  "option_discrimination": 0.00
}

All scores must be between 0 and 1, with at most two decimal places. Do not include additional text.

Evaluate how strongly the following generated report supports the specified accepted answer option.

Question: {question_json}
All answer options: {options_json}
Accepted answer option: 
{accepted_option_json}
Other accepted answer options, if any: 
{other_accepted_options_json}
Generated report: {report_json}

Evaluate the report according to the system rubric.
Return only the required JSON object.
\end{lstlisting}
\end{promptbox}

\begin{promptbox}[Prompt for LLM Judge in Evaluation]
\begin{lstlisting}[
    basicstyle=\ttfamily\footnotesize,
    breaklines=true,
    columns=fullflexible,
    keepspaces=true,
    showstringspaces=false
]
You are an video understanding expert evaluating how well the assistant generated report solve the task.

Given VIDEO, INSTRUCTION, ground-truth answer GOLD, and assistant-generated REPORT, assess the quality of the report based on these rules. At the end, you should assign an integer rate between 1 to 5 (1 for low quality; 2, 3, 4 for different degree of partial helpfulness; 5 for perfect) for each criterion:

*Section 1: correctness*
- answer_score. Does the report agree with the ground-truth answer? Accept paraphrases and equivalent descriptions. Penalize essential contradictions.
- object_identification. Does the report identifies objects of interest? The report should contain analysis of objects related to the instruction.
- temporal_tracking. Does the report describe relevant objects' motion or state precisely? The report should give precise motions and state changes of objects across frames.

*Section 2: explanation*
- faithfulness. Is the report faithful to the video? The report's content should be inferrable from the video. Penalize hallucinations.
- completeness. Is the report complete? The report should have thoroughful analysis on instructions and video. Penalize missing out key evidence or core events.
- coherent_reasoning. Is the report causal coherent? The report should have solid logic and steps during reasoning. Penalize contradiction between reasoning and conclusion.

*Section 3: summary*
- final_rate. Your final judgement rate upon this report's quality after section 1 and 2. Choose within (1, 2, 3, 4, 5).
- reason. A paragraph summarize your evaluation.

VIDEO: {video}
INSTRUCTION: {instruction}
GOLD: {gold answer}
REPORT: {report}
Return only a JSON object with exactly these fields:
{
  "answer_score": int,
  "object_identification": int,
  "temporal_tracking": int,
  "faithfulness": int,
  "completeness": int,
  "coherent_reasoning": int,
  "final_rate": int,
  "reason": "your evaluation"
}

All ratings must be within (1, 2, 3, 4, 5). Do not include additional text.
\end{lstlisting}
\end{promptbox}

%% file: main.bib
@String(CVPR= {IEEE Conf. Comput. Vis. Pattern Recog.})

@String(ICCV= {Int. Conf. Comput. Vis.})

@String(ICLR = {Int. Conf. Learn. Represent.})

@String(CVPR  = {CVPR})

@String(ICCV  = {ICCV})

@String(ICLR  = {ICLR})

@inproceedings{kipf2022conditional,
    author = {Kipf, Thomas
              and Elsayed, Gamaleldin F.
              and Mahendran, Aravindh
              and Stone, Austin
              and Sabour, Sara
              and Heigold, Georg
              and Jonschkowski, Rico
              and Dosovitskiy, Alexey
              and Greff, Klaus},
    title = {{Conditional Object-Centric Learning from Video}},
    booktitle = {International Conference on Learning Representations (ICLR)},
    year  = {2022}
}

@inproceedings{NEURIPS2020_8511df98,
 author = {Locatello, Francesco and Weissenborn, Dirk and Unterthiner, Thomas and Mahendran, Aravindh and Heigold, Georg and Uszkoreit, Jakob and Dosovitskiy, Alexey and Kipf, Thomas},
 booktitle = {Advances in Neural Information Processing Systems},
 editor = {H. Larochelle and M. Ranzato and R. Hadsell and M.F. Balcan and H. Lin},
 pages = {11525--11538},
 publisher = {Curran Associates, Inc.},
 title = {Object-Centric Learning with Slot Attention},
 url = {https://proceedings.neurips.cc/paper_files/paper/2020/file/8511df98c02ab60aea1b2356c013bc0f-Paper.pdf},
 volume = {33},
 year = {2020}
}

@misc{chen2023videollmmodelingvideosequence,
      title={VideoLLM: Modeling Video Sequence with Large Language Models}, 
      author={Guo Chen and Yin-Dong Zheng and Jiahao Wang and Jilan Xu and Yifei Huang and Junting Pan and Yi Wang and Yali Wang and Yu Qiao and Tong Lu and Limin Wang},
      year={2023},
      eprint={2305.13292},
      archivePrefix={arXiv},
      primaryClass={cs.CV},
      url={https://arxiv.org/abs/2305.13292}, 
}

@inproceedings{tang2025objectmllm,
    title={How Can Objects Help Video-Language Understanding?}, 
    author={Zitian Tang and Shijie Wang and Junho Cho and Jaewook Yoo and Chen Sun},
    booktitle={ICCV},
    year={2025}
}

@inproceedings{fan2025videoagent,
  title={Videoagent: A memory-augmented multimodal agent for video understanding},
  author={Fan, Yue and Ma, Xiaojian and Wu, Rujie and Du, Yuntao and Li, Jiaqi and Gao, Zhi and Li, Qing},
  booktitle={European Conference on Computer Vision},
  pages={75--92},
  year={2025},
  organization={Springer}}

@InProceedings{Wu_2026_CVPR,
    author    = {Wu, Xiyang and Li, Zongxia and Jin, Jihui and KV, Gouthaman and Raj, Vishnu and Sinha, Nilotpal and Chen, Jingxi and Du, Fan and Manocha, Dinesh},
    title     = {MASS: Motion-Aware Spatial-temporal Grounding for Physics Reasoning and Comprehension in Vision-Language Models},
    booktitle = {Proceedings of the IEEE/CVF Conference on Computer Vision and Pattern Recognition (CVPR) Findings},
    month     = {June},
    year      = {2026},
    pages     = {9433-9443}
}

@article{yuan2026vad,
  title={O-VAD: Industrial Video Anomaly Detection through Object-Centric Tracking and Reasoning},
  author={Yuan, Mei and Long, Qi and Wu, Qifeng and Li, Zhenyang and Zhao, Yizhou and Wang, Lei and Liu, Yang and Xu, Min},
  journal={arXiv preprint arXiv:2607.18142},
  year={2026}
}

@inproceedings{
yao2023react,
title={ReAct: Synergizing Reasoning and Acting in Language Models},
author={Shunyu Yao and Jeffrey Zhao and Dian Yu and Nan Du and Izhak Shafran and Karthik R Narasimhan and Yuan Cao},
booktitle={The Eleventh International Conference on Learning Representations },
year={2023},
url={https://openreview.net/forum?id=WE_vluYUL-X}
}

@inproceedings{NEURIPS2023_d842425e,
 author = {Schick, Timo and Dwivedi-Yu, Jane and Dessi, Roberto and Raileanu, Roberta and Lomeli, Maria and Hambro, Eric and Zettlemoyer, Luke and Cancedda, Nicola and Scialom, Thomas},
 booktitle = {Advances in Neural Information Processing Systems},
 doi = {10.52202/075280-2997},
 editor = {A. Oh and T. Naumann and A. Globerson and K. Saenko and M. Hardt and S. Levine},
 pages = {68539--68551},
 publisher = {Curran Associates, Inc.},
 title = {Toolformer: Language Models Can Teach Themselves to Use Tools},
 url = {https://proceedings.neurips.cc/paper_files/paper/2023/file/d842425e4bf79ba039352da0f658a906-Paper-Conference.pdf},
 volume = {36},
 year = {2023}
}

@misc{yuan2025thinkvideosagenticlongvideo,
      title={Think With Videos For Agentic Long-Video Understanding}, 
      author={Huaying Yuan and Zheng Liu and Junjie Zhou and Hongjin Qian and Yan Shu and Nicu Sebe and Ji-Rong Wen and Zhicheng Dou},
      year={2025},
      eprint={2506.10821},
      archivePrefix={arXiv},
      primaryClass={cs.CV},
      url={https://arxiv.org/abs/2506.10821}, 
}

@inproceedings{
zhi2025videoagent,
title={VideoAgent2: Enhancing the {LLM}-Based Agent System for Long-Form Video Understanding by Uncertainty-Aware CoT},
author={Zhuo Zhi and Qiangqiang Wu and Minghe Shen and Wenbo Li and Yinchuan Li and Kun Shao and Kaiwen Zhou},
booktitle={Workshop on Scaling Environments for Agents},
year={2025},
url={https://openreview.net/forum?id=MD8QyIZIoE}
}

@InProceedings{Li_2026_CVPR,
    author    = {Li, Chenglin and Chen, Qianglong and Han, Feng and Wang, Yikun and Yin, Xingxi and Gong, Yan and Li, Ruilin and Zhang, Yin and Wang, Jiaqi},
    title     = {VideoThinker: Building Agentic VideoLLMs with LLM-Guided Tool Reasoning},
    booktitle = {Proceedings of the IEEE/CVF Conference on Computer Vision and Pattern Recognition (CVPR) Findings},
    month     = {June},
    year      = {2026},
    pages     = {8226-8236}
}

@inproceedings{NEURIPS2022_b1efde53,
 author = {Ouyang, Long and Wu, Jeffrey and Jiang, Xu and Almeida, Diogo and Wainwright, Carroll and Mishkin, Pamela and Zhang, Chong and Agarwal, Sandhini and Slama, Katarina and Ray, Alex and Schulman, John and Hilton, Jacob and Kelton, Fraser and Miller, Luke and Simens, Maddie and Askell, Amanda and Welinder, Peter and Christiano, Paul F and Leike, Jan and Lowe, Ryan},
 booktitle = {Advances in Neural Information Processing Systems},
 doi = {10.52202/068431-2011},
 editor = {S. Koyejo and S. Mohamed and A. Agarwal and D. Belgrave and K. Cho and A. Oh},
 pages = {27730--27744},
 publisher = {Curran Associates, Inc.},
 title = {Training language models to follow instructions with human feedback},
 url = {https://proceedings.neurips.cc/paper_files/paper/2022/file/b1efde53be364a73914f58805a001731-Paper-Conference.pdf},
 volume = {35},
 year = {2022}
}

@inproceedings{NEURIPS2022_639a9a17,
 author = {Zelikman, Eric and Wu, Yuhuai and Mu, Jesse and Goodman, Noah},
 booktitle = {Advances in Neural Information Processing Systems},
 doi = {10.52202/068431-1126},
 editor = {S. Koyejo and S. Mohamed and A. Agarwal and D. Belgrave and K. Cho and A. Oh},
 pages = {15476--15488},
 publisher = {Curran Associates, Inc.},
 title = {STaR: Bootstrapping Reasoning With Reasoning},
 url = {https://proceedings.neurips.cc/paper_files/paper/2022/file/639a9a172c044fbb64175b5fad42e9a5-Paper-Conference.pdf},
 volume = {35},
 year = {2022}
}

@article{Guo_2025,
   title={DeepSeek-R1 incentivizes reasoning in LLMs through reinforcement learning},
   volume={645},
   ISSN={1476-4687},
   url={http://dx.doi.org/10.1038/s41586-025-09422-z},
   DOI={10.1038/s41586-025-09422-z},
   number={8081},
   journal={Nature},
   publisher={Springer Science and Business Media LLC},
   author={Guo, Daya and Yang, Dejian and Zhang, Haowei and Song, Junxiao and Wang, Peiyi and Zhu, Qihao and Xu, Runxin and Zhang, Ruoyu and Ma, Shirong and Bi, Xiao and Zhang, Xiaokang and Yu, Xingkai and Wu, Yu and Wu, Z. F. and Gou, Zhibin and Shao, Zhihong and Li, Zhuoshu and Gao, Ziyi and Liu, Aixin and Xue, Bing and Wang, Bingxuan and Wu, Bochao and Feng, Bei and Lu, Chengda and Zhao, Chenggang and Deng, Chengqi and Ruan, Chong and Dai, Damai and Chen, Deli and Ji, Dongjie and Li, Erhang and Lin, Fangyun and Dai, Fucong and Luo, Fuli and Hao, Guangbo and Chen, Guanting and Li, Guowei and Zhang, H. and Xu, Hanwei and Ding, Honghui and Gao, Huazuo and Qu, Hui and Li, Hui and Guo, Jianzhong and Li, Jiashi and Chen, Jingchang and Yuan, Jingyang and Tu, Jinhao and Qiu, Junjie and Li, Junlong and Cai, J. L. and Ni, Jiaqi and Liang, Jian and Chen, Jin and Dong, Kai and Hu, Kai and You, Kaichao and Gao, Kaige and Guan, Kang and Huang, Kexin and Yu, Kuai and Wang, Lean and Zhang, Lecong and Zhao, Liang and Wang, Litong and Zhang, Liyue and Xu, Lei and Xia, Leyi and Zhang, Mingchuan and Zhang, Minghua and Tang, Minghui and Zhou, Mingxu and Li, Meng and Wang, Miaojun and Li, Mingming and Tian, Ning and Huang, Panpan and Zhang, Peng and Wang, Qiancheng and Chen, Qinyu and Du, Qiushi and Ge, Ruiqi and Zhang, Ruisong and Pan, Ruizhe and Wang, Runji and Chen, R. J. and Jin, R. L. and Chen, Ruyi and Lu, Shanghao and Zhou, Shangyan and Chen, Shanhuang and Ye, Shengfeng and Wang, Shiyu and Yu, Shuiping and Zhou, Shunfeng and Pan, Shuting and Li, S. S. and Zhou, Shuang and Wu, Shaoqing and Yun, Tao and Pei, Tian and Sun, Tianyu and Wang, T. and Zeng, Wangding and Liu, Wen and Liang, Wenfeng and Gao, Wenjun and Yu, Wenqin and Zhang, Wentao and Xiao, W. L. and An, Wei and Liu, Xiaodong and Wang, Xiaohan and Chen, Xiaokang and Nie, Xiaotao and Cheng, Xin and Liu, Xin and Xie, Xin and Liu, Xingchao and Yang, Xinyu and Li, Xinyuan and Su, Xuecheng and Lin, Xuheng and Li, X. Q. and Jin, Xiangyue and Shen, Xiaojin and Chen, Xiaosha and Sun, Xiaowen and Wang, Xiaoxiang and Song, Xinnan and Zhou, Xinyi and Wang, Xianzu and Shan, Xinxia and Li, Y. K. and Wang, Y. Q. and Wei, Y. X. and Zhang, Yang and Xu, Yanhong and Li, Yao and Zhao, Yao and Sun, Yaofeng and Wang, Yaohui and Yu, Yi and Zhang, Yichao and Shi, Yifan and Xiong, Yiliang and He, Ying and Piao, Yishi and Wang, Yisong and Tan, Yixuan and Ma, Yiyang and Liu, Yiyuan and Guo, Yongqiang and Ou, Yuan and Wang, Yuduan and Gong, Yue and Zou, Yuheng and He, Yujia and Xiong, Yunfan and Luo, Yuxiang and You, Yuxiang and Liu, Yuxuan and Zhou, Yuyang and Zhu, Y. X. and Huang, Yanping and Li, Yaohui and Zheng, Yi and Zhu, Yuchen and Ma, Yunxian and Tang, Ying and Zha, Yukun and Yan, Yuting and Ren, Z. Z. and Ren, Zehui and Sha, Zhangli and Fu, Zhe and Xu, Zhean and Xie, Zhenda and Zhang, Zhengyan and Hao, Zhewen and Ma, Zhicheng and Yan, Zhigang and Wu, Zhiyu and Gu, Zihui and Zhu, Zijia and Liu, Zijun and Li, Zilin and Xie, Ziwei and Song, Ziyang and Pan, Zizheng and Huang, Zhen and Xu, Zhipeng and Zhang, Zhongyu and Zhang, Zhen},
   year={2025}, month={Sept}, pages={633–638} }

@InProceedings{Jiang_2026_CVPR,
    author    = {Jiang, Yifan and Wang, Yueying and Zhao, Rui and Parag, Toufiq and Chen, Zhimin and Liao, Zhenyu and Unnikrishnan, Jayakrishnan},
    title     = {VIDEOP2R: Video Understanding from Perception to Reasoning},
    booktitle = {Proceedings of the IEEE/CVF Conference on Computer Vision and Pattern Recognition (CVPR) Findings},
    month     = {June},
    year      = {2026},
    pages     = {8303-8313}
}

@inproceedings{
carion2026sam,
title={{SAM} 3: Segment Anything with Concepts},
author={Nicolas Carion and Laura Gustafson and Yuan-Ting Hu and Shoubhik Debnath and Ronghang Hu and Didac Suris Coll-Vinent and Chaitanya Ryali and Kalyan Vasudev Alwala and Haitham Khedr and Andrew Huang and Jie Lei and Tengyu Ma and Baishan Guo and Arpit Kalla and Markus Marks and Joseph Greer and Meng Wang and Peize Sun and Roman R{\"a}dle and Triantafyllos Afouras and Effrosyni Mavroudi and Katherine Xu and Tsung-Han Wu and Yu Zhou and Liliane Momeni and RISHI HAZRA and Shuangrui Ding and Sagar Vaze and Francois Porcher and Feng Li and Siyuan Li and Aishwarya Kamath and Ho Kei Cheng and Piotr Dollar and Nikhila Ravi and Kate Saenko and Pengchuan Zhang and Christoph Feichtenhofer},
booktitle={The Fourteenth International Conference on Learning Representations},
year={2026},
url={https://openreview.net/forum?id=r35clVtGzw}
}

@article{sun2025tracking,
  title={Tracking and Understanding Object Transformations},
  author={Sun, Yihong and Yang, Xinyu and Sun, Jennifer J and Hariharan, Bharath},
  journal={Advances in Neural Information Processing Systems},
  year={2025}
}

@misc{shao2024deepseekmathpushinglimitsmathematical,
      title={DeepSeekMath: Pushing the Limits of Mathematical Reasoning in Open Language Models}, 
      author={Zhihong Shao and Peiyi Wang and Qihao Zhu and Runxin Xu and Junxiao Song and Xiao Bi and Haowei Zhang and Mingchuan Zhang and Y. K. Li and Y. Wu and Daya Guo},
      year={2024},
      eprint={2402.03300},
      archivePrefix={arXiv},
      primaryClass={cs.CL},
      url={https://arxiv.org/abs/2402.03300}, 
}

@INPROCEEDINGS {11094186,
author = { Li, Wenqiao and Gu, Yao and Chen, Xintao and Xu, Xiaohao and Hu, Ming and Huang, Xiaonan and Wu, Yingna },
booktitle = { 2025 IEEE/CVF Conference on Computer Vision and Pattern Recognition (CVPR) },
title = {{ Towards Visual Discrimination and Reasoning of Real-World Physical Dynamics: Physics-Grounded Anomaly Detection }},
year = {2025},
volume = {},
ISSN = {},
pages = {30409-30419},
doi = {10.1109/CVPR52734.2025.02831},
url = {https://doi.ieeecomputersociety.org/10.1109/CVPR52734.2025.02831},
publisher = {IEEE Computer Society},
address = {Los Alamitos, CA, USA},
month =Jun}

@InProceedings{Tateno_2026_CVPR,
    author    = {Tateno, Masatoshi and Kato, Gido and Kataoka, Hirokatsu and Sato, Yoichi and Yagi, Takuma},
    title     = {HanDyVQA: A Video QA Benchmark for Fine-Grained Hand-Object Interaction Dynamics},
    booktitle = {Proceedings of the IEEE/CVF Conference on Computer Vision and Pattern Recognition (CVPR)},
    month     = {June},
    year      = {2026},
    pages     = {3455-3465}
}

@misc{openai2024gpt4technicalreport,
      title={GPT-4 Technical Report}, 
      author={OpenAI and Josh Achiam and Steven Adler and Sandhini Agarwal and Lama Ahmad and Ilge Akkaya and Florencia Leoni Aleman and Diogo Almeida and Janko Altenschmidt and Sam Altman and Shyamal Anadkat and Red Avila and Igor Babuschkin and Suchir Balaji and Valerie Balcom and Paul Baltescu and Haiming Bao and Mohammad Bavarian and Jeff Belgum and Irwan Bello and Jake Berdine and Gabriel Bernadett-Shapiro and Christopher Berner and Lenny Bogdonoff and Oleg Boiko and Madelaine Boyd and Anna-Luisa Brakman and Greg Brockman and Tim Brooks and Miles Brundage and Kevin Button and Trevor Cai and Rosie Campbell and Andrew Cann and Brittany Carey and Chelsea Carlson and Rory Carmichael and Brooke Chan and Che Chang and Fotis Chantzis and Derek Chen and Sully Chen and Ruby Chen and Jason Chen and Mark Chen and Ben Chess and Chester Cho and Casey Chu and Hyung Won Chung and Dave Cummings and Jeremiah Currier and Yunxing Dai and Cory Decareaux and Thomas Degry and Noah Deutsch and Damien Deville and Arka Dhar and David Dohan and Steve Dowling and Sheila Dunning and Adrien Ecoffet and Atty Eleti and Tyna Eloundou and David Farhi and Liam Fedus and Niko Felix and Simón Posada Fishman and Juston Forte and Isabella Fulford and Leo Gao and Elie Georges and Christian Gibson and Vik Goel and Tarun Gogineni and Gabriel Goh and Rapha Gontijo-Lopes and Jonathan Gordon and Morgan Grafstein and Scott Gray and Ryan Greene and Joshua Gross and Shixiang Shane Gu and Yufei Guo and Chris Hallacy and Jesse Han and Jeff Harris and Yuchen He and Mike Heaton and Johannes Heidecke and Chris Hesse and Alan Hickey and Wade Hickey and Peter Hoeschele and Brandon Houghton and Kenny Hsu and Shengli Hu and Xin Hu and Joost Huizinga and Shantanu Jain and Shawn Jain and Joanne Jang and Angela Jiang and Roger Jiang and Haozhun Jin and Denny Jin and Shino Jomoto and Billie Jonn and Heewoo Jun and Tomer Kaftan and Łukasz Kaiser and Ali Kamali and Ingmar Kanitscheider and Nitish Shirish Keskar and Tabarak Khan and Logan Kilpatrick and Jong Wook Kim and Christina Kim and Yongjik Kim and Jan Hendrik Kirchner and Jamie Kiros and Matt Knight and Daniel Kokotajlo and Łukasz Kondraciuk and Andrew Kondrich and Aris Konstantinidis and Kyle Kosic and Gretchen Krueger and Vishal Kuo and Michael Lampe and Ikai Lan and Teddy Lee and Jan Leike and Jade Leung and Daniel Levy and Chak Ming Li and Rachel Lim and Molly Lin and Stephanie Lin and Mateusz Litwin and Theresa Lopez and Ryan Lowe and Patricia Lue and Anna Makanju and Kim Malfacini and Sam Manning and Todor Markov and Yaniv Markovski and Bianca Martin and Katie Mayer and Andrew Mayne and Bob McGrew and Scott Mayer McKinney and Christine McLeavey and Paul McMillan and Jake McNeil and David Medina and Aalok Mehta and Jacob Menick and Luke Metz and Andrey Mishchenko and Pamela Mishkin and Vinnie Monaco and Evan Morikawa and Daniel Mossing and Tong Mu and Mira Murati and Oleg Murk and David Mély and Ashvin Nair and Reiichiro Nakano and Rajeev Nayak and Arvind Neelakantan and Richard Ngo and Hyeonwoo Noh and Long Ouyang and Cullen O'Keefe and Jakub Pachocki and Alex Paino and Joe Palermo and Ashley Pantuliano and Giambattista Parascandolo and Joel Parish and Emy Parparita and Alex Passos and Mikhail Pavlov and Andrew Peng and Adam Perelman and Filipe de Avila Belbute Peres and Michael Petrov and Henrique Ponde de Oliveira Pinto and Michael and Pokorny and Michelle Pokrass and Vitchyr H. Pong and Tolly Powell and Alethea Power and Boris Power and Elizabeth Proehl and Raul Puri and Alec Radford and Jack Rae and Aditya Ramesh and Cameron Raymond and Francis Real and Kendra Rimbach and Carl Ross and Bob Rotsted and Henri Roussez and Nick Ryder and Mario Saltarelli and Ted Sanders and Shibani Santurkar and Girish Sastry and Heather Schmidt and David Schnurr and John Schulman and Daniel Selsam and Kyla Sheppard and Toki Sherbakov and Jessica Shieh and Sarah Shoker and Pranav Shyam and Szymon Sidor and Eric Sigler and Maddie Simens and Jordan Sitkin and Katarina Slama and Ian Sohl and Benjamin Sokolowsky and Yang Song and Natalie Staudacher and Felipe Petroski Such and Natalie Summers and Ilya Sutskever and Jie Tang and Nikolas Tezak and Madeleine B. Thompson and Phil Tillet and Amin Tootoonchian and Elizabeth Tseng and Preston Tuggle and Nick Turley and Jerry Tworek and Juan Felipe Cerón Uribe and Andrea Vallone and Arun Vijayvergiya and Chelsea Voss and Carroll Wainwright and Justin Jay Wang and Alvin Wang and Ben Wang and Jonathan Ward and Jason Wei and CJ Weinmann and Akila Welihinda and Peter Welinder and Jiayi Weng and Lilian Weng and Matt Wiethoff and Dave Willner and Clemens Winter and Samuel Wolrich and Hannah Wong and Lauren Workman and Sherwin Wu and Jeff Wu and Michael Wu and Kai Xiao and Tao Xu and Sarah Yoo and Kevin Yu and Qiming Yuan and Wojciech Zaremba and Rowan Zellers and Chong Zhang and Marvin Zhang and Shengjia Zhao and Tianhao Zheng and Juntang Zhuang and William Zhuk and Barret Zoph},
      year={2024},
      eprint={2303.08774},
      archivePrefix={arXiv},
      primaryClass={cs.CL},
      url={https://arxiv.org/abs/2303.08774}, 
}

@inproceedings{
hu2022lora,
title={Lo{RA}: Low-Rank Adaptation of Large Language Models},
author={Edward J Hu and yelong shen and Phillip Wallis and Zeyuan Allen-Zhu and Yuanzhi Li and Shean Wang and Lu Wang and Weizhu Chen},
booktitle={International Conference on Learning Representations},
year={2022},
url={https://openreview.net/forum?id=nZeVKeeFYf9}
}

@inproceedings{NEURIPS2023_77c33e6a,
 author = {Shen, Yongliang and Song, Kaitao and Tan, Xu and Li, Dongsheng and Lu, Weiming and Zhuang, Yueting},
 booktitle = {Advances in Neural Information Processing Systems},
 doi = {10.52202/075280-1657},
 editor = {A. Oh and T. Naumann and A. Globerson and K. Saenko and M. Hardt and S. Levine},
 pages = {38154--38180},
 publisher = {Curran Associates, Inc.},
 title = {HuggingGPT: Solving AI Tasks with ChatGPT and its Friends in Hugging Face},
 url = {https://proceedings.neurips.cc/paper_files/paper/2023/file/77c33e6a367922d003ff102ffb92b658-Paper-Conference.pdf},
 volume = {36},
 year = {2023}
}

@article{dai2026sagent,
  title   = {S-Agent: Spatial Tool-Use Elicits Reasoning for Spatial Intelligence},
  author  = {Dai, Yalun and Li, Hao and Tian, Shulin and Yao, Runmao and
             Dong, Yuhao and Hong, Fangzhou and Chen, Zhaoxi and Liu, Fangfu and
             Wang, Tao and Yap, Kim-Hui and
             Liu, Ziwei},
  journal = {Technical Report},
  year    = {2026}
}

@article{shi2026weaver,
  title={Weaver: End-to-End Agentic System Training for Video Interleaved Reasoning},
  author={Shi, Yudi and Di, Shangzhe and Chen, Qirui and Wang, Qinian and Cai, Jiayin and Jiang, Xiaolong and Hu, Yao and Xie, Weidi},
  journal={arXiv preprint arXiv:2602.05829},
  year={2026}
}

@article{DBLP:journals/corr/abs-1810-04805,
  author    = {Jacob Devlin and
               Ming{-}Wei Chang and
               Kenton Lee and
               Kristina Toutanova},
  title     = {{BERT:} Pre-training of Deep Bidirectional Transformers for Language
               Understanding},
  journal   = {CoRR},
  volume    = {abs/1810.04805},
  year      = {2018},
  url       = {http://arxiv.org/abs/1810.04805},
  archivePrefix = {arXiv},
  eprint    = {1810.04805},
  bibsource = {dblp computer science bibliography, https://dblp.org}
}

@misc{bai2025qwen3vltechnicalreport,
      title={Qwen3-VL Technical Report}, 
      author={Shuai Bai and Yuxuan Cai and Ruizhe Chen and Keqin Chen and Xionghui Chen and Zesen Cheng and Lianghao Deng and Wei Ding and Chang Gao and Chunjiang Ge and Wenbin Ge and Zhifang Guo and Qidong Huang and Jie Huang and Fei Huang and Binyuan Hui and Shutong Jiang and Zhaohai Li and Mingsheng Li and Mei Li and Kaixin Li and Zicheng Lin and Junyang Lin and Xuejing Liu and Jiawei Liu and Chenglong Liu and Yang Liu and Dayiheng Liu and Shixuan Liu and Dunjie Lu and Ruilin Luo and Chenxu Lv and Rui Men and Lingchen Meng and Xuancheng Ren and Xingzhang Ren and Sibo Song and Yuchong Sun and Jun Tang and Jianhong Tu and Jianqiang Wan and Peng Wang and Pengfei Wang and Qiuyue Wang and Yuxuan Wang and Tianbao Xie and Yiheng Xu and Haiyang Xu and Jin Xu and Zhibo Yang and Mingkun Yang and Jianxin Yang and An Yang and Bowen Yu and Fei Zhang and Hang Zhang and Xi Zhang and Bo Zheng and Humen Zhong and Jingren Zhou and Fan Zhou and Jing Zhou and Yuanzhi Zhu and Ke Zhu},
      year={2025},
      eprint={2511.21631},
      archivePrefix={arXiv},
      primaryClass={cs.CV},
      url={https://arxiv.org/abs/2511.21631}, 
}
